\pdfoutput=1

\documentclass[10pt,twocolumn,letterpaper]{article}

\usepackage[pagenumbers]{cvpr}

\usepackage{cuted}      
\usepackage{currfile}
\usepackage{caption}    
\usepackage{multirow}
\usepackage{makecell}
\usepackage{tabularx}
\usepackage{xspace}
\usepackage{bm}
\usepackage[inline]{enumitem}
\usepackage{colortbl}
\usepackage{pifont}
\usepackage{tikz}
\usetikzlibrary{arrows.meta,calc,positioning,shadows,shadows.blur,shadings}
\usetikzlibrary{arrows.meta,calc}
\definecolor{ubNavy}{HTML}{0B2A4A}\definecolor{ubInk}{HTML}{1E3350}\definecolor{ubDeep}{HTML}{1F4E99}%
\definecolor{ubRoyal}{HTML}{2F6BD1}\definecolor{ubAzure}{HTML}{3B8EEA}\definecolor{ubSky}{HTML}{6BB6F5}%
\definecolor{ubIce}{HTML}{CFE6FB}\definecolor{ubFrost}{HTML}{EEF6FE}\definecolor{ubSteel}{HTML}{5E7896}\definecolor{ubMist}{HTML}{A9BCD3}%

\providecommand{\ubFC}{\sffamily\mdseries\fontsize{6}{6.9}\selectfont}
\makeatletter
\newcommand{\ub@glyph}[2]{
  \ifcsname ub@g@#1\endcsname\csname ub@g@#1\endcsname{#2}\fi}
\newcommand{\ubIco}[5]{\begin{scope}[shift={(#2,#3)}]\fill[#5] (0,0) circle (#4);%
  \begin{scope}[scale=#4*0.62, line cap=round, line join=round]\ub@glyph{#1}{#5}\end{scope}\end{scope}}
\newcommand{\ubGlyph}[5]{\begin{scope}[shift={(#2,#3)}, scale=#4, line cap=round, line join=round]%
  \begin{scope}[every path/.append style={}]\colorlet{ubGlyphC}{#5}\ub@glyph{#1}{white}\end{scope}\end{scope}}
\expandafter\def\csname ub@g@truck\endcsname#1{\fill[white, rounded corners=0.08] (-1,-0.42) rectangle (0.28,0.62);
  \fill[white, rounded corners=0.1] (0.36,-0.42) -- (0.36,0.34) -- (0.72,0.34) -- (1,0.02) -- (1,-0.42) -- cycle;
  \fill[#1] (0.48,0.0) rectangle (0.78,0.24);
  \fill[white] (-0.58,-0.56) circle (0.24); \fill[white] (0.62,-0.56) circle (0.24);
  \fill[#1] (-0.58,-0.56) circle (0.1); \fill[#1] (0.62,-0.56) circle (0.1);}
\expandafter\def\csname ub@g@pallet\endcsname#1{\fill[white, rounded corners=0.06] (-0.92,-0.38) rectangle (-0.04,0.3);
  \fill[white, rounded corners=0.06] (0.04,-0.38) rectangle (0.92,0.3); \fill[white, rounded corners=0.06] (-0.5,0.38) rectangle (0.42,0.95);
  \fill[white] (-1,-0.72) rectangle (1,-0.5); \fill[#1] (-0.62,-0.72) rectangle (-0.38,-0.6); \fill[#1] (0.38,-0.72) rectangle (0.62,-0.6);}
\expandafter\def\csname ub@g@arm\endcsname#1{\fill[white, rounded corners=0.05] (-0.95,-0.95) rectangle (-0.25,-0.72);
  \draw[white, line width=2.4pt] (-0.6,-0.72) -- (-0.42,0.38) -- (0.52,0.1);
  \fill[white] (-0.42,0.38) circle (0.2); \fill[#1] (-0.42,0.38) circle (0.08);
  \fill[white, rounded corners=0.04] (0.42,-0.42) rectangle (0.95,0.0); \draw[white, line width=1.6pt] (0.6,0.0) -- (0.6,0.14);}
\expandafter\def\csname ub@g@cam\endcsname#1{\fill[white, rounded corners=0.14] (-1,-0.62) rectangle (1,0.5);
  \fill[white, rounded corners=0.06] (-0.42,0.42) rectangle (0.1,0.72); \fill[#1] (0.02,-0.06) circle (0.4); \fill[white] (0.02,-0.06) circle (0.2);
  \fill[#1] (0.68,0.28) circle (0.09);}
\expandafter\def\csname ub@g@lidar\endcsname#1{\fill[white, rounded corners=0.1] (-0.34,-0.82) rectangle (0.34,0.42);
  \fill[#1] (-0.34,-0.1) rectangle (0.34,0.02);
  \foreach \r in {0.62,0.92} {\draw[white, line width=1.1pt] ([shift={(150:\r)}]0,-0.2) arc (150:210:\r); \draw[white, line width=1.1pt] ([shift={(-30:\r)}]0,-0.2) arc (-30:30:\r);}}
\expandafter\def\csname ub@g@cup\endcsname#1{\fill[white, rounded corners=0.05] (-0.16,0.06) rectangle (0.16,0.98);
  \fill[white] (-0.86,-0.86) -- (0.86,-0.86) -- (0.42,0.12) -- (-0.42,0.12) -- cycle;
  \draw[#1, line width=0.9pt] (-0.62,-0.42) -- (0.62,-0.42);}
\expandafter\def\csname ub@g@lock\endcsname#1{\draw[white, line width=2.2pt] (-0.44,0.0) -- (-0.44,0.42) arc (180:0:0.44) -- (0.44,0.0);
  \fill[white, rounded corners=0.1] (-0.78,-0.9) rectangle (0.78,0.08); \fill[#1] (0,-0.3) circle (0.16); \fill[#1] (-0.06,-0.66) rectangle (0.06,-0.32);}
\expandafter\def\csname ub@g@eye\endcsname#1{\fill[white] (-1,0) .. controls (-0.5,0.72) and (0.5,0.72) .. (1,0) .. controls (0.5,-0.72) and (-0.5,-0.72) .. (-1,0) -- cycle;
  \fill[#1] (0,0) circle (0.36); \fill[white] (0.12,0.12) circle (0.11);}
\expandafter\def\csname ub@g@branch\endcsname#1{\draw[white, line width=1.8pt] (0,-0.62) -- (0,-0.1) -- (-0.62,0.48) (0,-0.1) -- (0.62,0.48);
  \fill[white] (0,-0.72) circle (0.24); \fill[white] (-0.66,0.56) circle (0.26); \fill[white] (0.66,0.56) circle (0.26); \fill[#1] (0.66,0.56) circle (0.11);}
\expandafter\def\csname ub@g@gear\endcsname#1{\foreach \a in {0,45,...,315} {\fill[white, rotate=\a] (-0.2,0.58) rectangle (0.2,0.98);}
  \fill[white] (0,0) circle (0.7); \fill[#1] (0,0) circle (0.3);}
\expandafter\def\csname ub@g@phys\endcsname#1{\fill[white, rounded corners=0.06] (-0.3,-0.25) rectangle (0.62,0.67);
  \draw[white, line width=1.4pt] (-0.98,0.42) -- (-0.48,0.42) (-0.86,0.12) -- (-0.48,0.12) (-0.98,-0.18) -- (-0.48,-0.18);
  \fill[white] (-0.3,-0.86) rectangle (0.9,-0.68);}
\expandafter\def\csname ub@g@shield\endcsname#1{\fill[white] (0,1) -- (0.86,0.66) -- (0.82,-0.06) .. controls (0.72,-0.56) and (0.34,-0.82) .. (0,-1) .. controls (-0.34,-0.82) and (-0.72,-0.56) .. (-0.82,-0.06) -- (-0.86,0.66) -- cycle;
  \draw[#1, line width=1.8pt] (-0.38,0.02) -- (-0.08,-0.3) -- (0.44,0.3);}
\expandafter\def\csname ub@g@list\endcsname#1{\fill[white, rounded corners=0.1] (-0.72,-0.98) rectangle (0.72,0.84); \fill[#1, rounded corners=0.06] (-0.3,0.7) rectangle (0.3,0.98);
  \fill[white, rounded corners=0.06] (-0.22,0.76) rectangle (0.22,0.92);
  \foreach \y in {0.32,-0.08,-0.48} {\fill[#1] (-0.48,{\y-0.06}) rectangle (-0.34,{\y+0.08}); \fill[#1] (-0.2,{\y-0.03}) rectangle (0.5,{\y+0.05});}}
\expandafter\def\csname ub@g@chart\endcsname#1{\fill[white] (-0.86,-0.82) rectangle (-0.38,0.0); \fill[white] (-0.24,-0.82) rectangle (0.24,0.42);
  \fill[white] (0.38,-0.82) rectangle (0.86,0.86); \fill[white] (-1,-0.98) rectangle (1,-0.86);}
\expandafter\def\csname ub@g@plug\endcsname#1{\fill[white, rounded corners=0.12] (-0.6,-0.36) rectangle (0.6,0.42);
  \fill[white] (-0.36,0.42) rectangle (-0.18,0.92); \fill[white] (0.18,0.42) rectangle (0.36,0.92); \fill[white] (-0.12,-0.98) rectangle (0.12,-0.36);}
\expandafter\def\csname ub@g@data\endcsname#1{\foreach \y in {-0.62,-0.06,0.5} {\fill[white] (-0.78,\y) rectangle (0.78,{\y+0.4}); \fill[white] (0,{\y+0.4}) ellipse (0.78 and 0.22);
  \fill[white] (0,\y) ellipse (0.78 and 0.22);} \draw[#1, line width=0.8pt] (-0.78,-0.06) arc (180:360:0.78 and 0.22) (-0.78,0.5) arc (180:360:0.78 and 0.22);}
\expandafter\def\csname ub@g@scan\endcsname#1{\fill[white, rounded corners=0.08] (-0.98,-0.36) rectangle (-0.46,0.36);
  \foreach \a in {-28,0,28} {\draw[white, line width=1.4pt] (-0.4,0) -- ++(\a:1.3);}}
\expandafter\def\csname ub@g@belt\endcsname#1{\draw[white, line width=1.6pt, rounded corners=0.32] (-0.98,-0.42) rectangle (0.98,0.22);
  \foreach \x in {-0.62,0,0.62} {\fill[white] (\x,-0.1) circle (0.17);} \fill[white, rounded corners=0.05] (-0.36,0.3) rectangle (0.24,0.82);}
\expandafter\def\csname ub@g@hall\endcsname#1{\fill[white] (-0.96,-0.86) -- (-0.96,0.24) -- (0,0.86) -- (0.96,0.24) -- (0.96,-0.86) -- cycle;
  \fill[#1] (-0.42,-0.86) rectangle (0.42,-0.06); \foreach \y in {-0.62,-0.38} {\fill[white] (-0.42,\y) rectangle (0.42,{\y+0.1});}}
\expandafter\def\csname ub@g@loop\endcsname#1{\draw[white, line width=1.8pt] (0.62,0.36) arc (30:200:0.72); \draw[white, line width=1.8pt] (-0.62,-0.36) arc (210:380:0.72);
  \fill[white] (0.62,0.36) -- ++(0.32,-0.12) -- ++(-0.34,-0.34) -- cycle; \fill[white] (-0.62,-0.36) -- ++(-0.32,0.12) -- ++(0.34,0.34) -- cycle;}
\expandafter\def\csname ub@g@deliv\endcsname#1{\fill[white, rounded corners=0.06] (-0.5,-0.12) rectangle (0.5,0.66);
  \draw[white, line width=1.4pt, rounded corners=0.2] (-0.98,-0.62) rectangle (0.98,-0.24); \draw[white, line width=1.2pt] (0.55,0.72) -- (0.75,0.92) -- (1.0,0.55);}
\expandafter\def\csname ub@g@disturb\endcsname#1{\fill[white, rounded corners=0.06, rotate around={12:(0.1,0.0)}] (-0.32,-0.5) rectangle (0.52,0.36);
  \fill[white] (-1,-0.72) rectangle (1,-0.58); \draw[white, line width=1.3pt, -{Stealth[length=2.2pt, width=2.4pt]}] (-0.95,0.62) -- (-0.4,0.62);
  \draw[white, line width=0.9pt] (-0.95,0.36) -- (-0.6,0.36);}
\expandafter\def\csname ub@g@collapse\endcsname#1{\fill[white, rounded corners=0.06, rotate around={-38:(0.0,-0.3)}] (-0.42,-0.62) rectangle (0.42,0.22);
  \fill[white] (-1,-0.78) rectangle (1,-0.64); \fill[white, rounded corners=0.05] (0.42,-0.62) rectangle (0.94,-0.18);
  \draw[white, line width=1.0pt] (-0.86,0.62) arc (150:60:0.5);}
\expandafter\def\csname ub@g@drop\endcsname#1{\fill[white, rounded corners=0.05] (-0.62,0.66) rectangle (0.62,0.9);
  \fill[white, rounded corners=0.06] (-0.38,-0.36) rectangle (0.38,0.32); \draw[white, line width=1.3pt, -{Stealth[length=2.2pt, width=2.4pt]}] (0,-0.42) -- (0,-0.96);
  \draw[white, line width=0.9pt] (-0.62,0.52) -- (-0.4,0.4) (0.62,0.52) -- (0.4,0.4);}
\makeatother
\usepackage[scaled=0.92]{helvet}   
\IfFileExists{ot1ubarial.fd}{
  \pdfmapfile{+ubarial.map}
  \newcommand{\ubto}{\char128\relax}\newcommand{\ubgt}{\char142\relax}
  \newcommand{\ubtimes}{\char130\relax}\newcommand{\ubdagger}{\char155\relax}}
  {\newcommand{\ubto}{$\rightarrow$}\newcommand{\ubgt}{$>$}\newcommand{\ubtimes}{$\times$}\newcommand{\ubdagger}{$^\dagger$}}

\graphicspath{{figs/}}

\definecolor{ubNavy}{HTML}{0B2A4A}    
\definecolor{ubInk}{HTML}{1E3350}     
\definecolor{ubDeep}{HTML}{1F4E99}    
\definecolor{ubRoyal}{HTML}{2F6BD1}   
\definecolor{ubAzure}{HTML}{3B8EEA}
\definecolor{ubSky}{HTML}{6BB6F5}
\definecolor{ubIce}{HTML}{CFE6FB}
\definecolor{ubFrost}{HTML}{EEF6FE}   
\definecolor{ubSteel}{HTML}{5E7896}   
\definecolor{ubMist}{HTML}{A9BCD3}    
\definecolor{ubOurs}{HTML}{7030A0}
\definecolor{ubOursBg}{HTML}{F0EAF6}

\AtBeginDocument{\setlength{\textfloatsep}{6pt plus 2pt minus 2pt}\setlength{\floatsep}{6pt plus 2pt minus 2pt}%
  \setlength{\dbltextfloatsep}{6pt plus 2pt minus 2pt}\setlength{\dblfloatsep}{6pt plus 2pt minus 2pt}%
  \setlength{\intextsep}{6pt plus 2pt minus 2pt}}
\setlist{leftmargin=*, itemsep=0pt, topsep=2pt, parsep=0pt}

\newcommand{\bench}{UnloadBench\xspace}
\newcommand{\ubs}{\textsc{ubs}\xspace}
\newcommand{\ecph}{e\textsc{cph}\xspace}

\newcommand{\grouprow}[2]{\multicolumn{#1}{l}{\color{ubDeep}\textit{#2}}\\}

\newcommand{\venue}[1]{\,{\color{ubSteel}\tiny #1}}
\newcommand{\cmark}{\ding{51}}
\newcommand{\xmark}{\ding{55}}
\newcommand{\na}{{\color{ubSteel}n/a}}
\newsavebox{\ubtabbox}
\newlength{\ubcolw}
\newcommand{\fittotab}[3]{\setlength{\tabcolsep}{3pt}\sbox{\ubtabbox}{#3}%
  \setlength{\tabcolsep}{\dimexpr\tabcolsep+(#1-\wd\ubtabbox)/#2\relax}\sbox{\ubtabbox}{#3}%
  \setlength{\tabcolsep}{\dimexpr\tabcolsep+(#1-\wd\ubtabbox)/#2\relax}#3}
\newcommand{\fitcols}[3]{\setlength{\ubcolw}{18pt}\sbox{\ubtabbox}{#3}%
  \addtolength{\ubcolw}{\dimexpr(#1-\wd\ubtabbox)/#2\relax}\sbox{\ubtabbox}{#3}%
  \addtolength{\ubcolw}{\dimexpr(#1-\wd\ubtabbox)/#2\relax}#3}

\newif\ifdraft
\draftfalse

\newcommand{\pending}[1]{{\color{red}\textbf{pending}}}


\newcommand{\uOrTZero}{95.5}

\newcommand{\uOrTTwo}{54.3}
\newcommand{\uOrTThree}{48.5}

\newcommand{\uOrTAllR}{68}

\newcommand{\uOroffTTwo}{38.2}

\newcommand{\uOursTZero}{96.0}

\newcommand{\uOursTAllR}{39}
\newcommand{\uOursTHard}{13.0}
\newcommand{\nOursT}{500}

\newcommand{\uOursPAll}{74.3}
\newcommand{\uOursPAllR}{74}

\newcommand{\uOrPZero}{98.8}
\newcommand{\uOrPOne}{99.6}

\newcommand{\uOrPAll}{89.0}
\newcommand{\uOrPAllR}{89}
\newcommand{\uOrPHard}{78.8}

\newcommand{\uRefPZero}{75.4}

\newcommand{\uRefPAllR}{50}

\newcommand{\uRefTAll}{3.4}
\newcommand{\uRefTAllR}{3}

\newcommand{\uVlmBigTAll}{0.1}

\newcommand{\uVlmBigPAll}{51.6}

\newcommand{\pctOursOrT}{57}
\newcommand{\pctOursOrTHard}{25}
\newcommand{\pctOursOrP}{83}
\newcommand{\pctRefOrT}{5}
\newcommand{\gOursRefT}{35.4}
\newcommand{\gOursRefTlo}{33.3}
\newcommand{\gOursRefThi}{37.6}
\newcommand{\pOursRefT}{0.006}
\newcommand{\gOursRefP}{24.7}
\newcommand{\gOursRefPlo}{22.2}
\newcommand{\gOursRefPhi}{27.1}

\newcommand{\pctYieldOursOrT}{83}
\newcommand{\pctYieldRefOrT}{43}
\newcommand{\tauLo}{0.33}
\newcommand{\tauHi}{0.73}

\newcommand{\dlvOrTHard}{78}
\newcommand{\dmgOrTHard}{6.8}
\newcommand{\nVoidPickLevel}{13}
\newcommand{\nPickLevel}{3{,}480}

\newcommand{\pressEtoELo}{42}
\newcommand{\pressEtoEHi}{88}

\newcommand{\fsOrT}{0}
\newcommand{\fsRefT}{0}
\newcommand{\fsOursT}{17}
\newcommand{\declOursT}{168}
\newcommand{\nOursTOneThree}{375}
\newcommand{\incOrTZero}{7.9}

\newcommand{\incOursTZero}{3.7}

\newcommand{\pctOroffOrT}{80}
\newcommand{\pFirstOursT}{100}
\newcommand{\pFirstOursP}{100}

\IfFileExists{sections/num_s_sens.tex}{
\newcommand{\sSensTauMin}{0.91}
}{\newcommand{\sSensTauMin}{??}}   
\IfFileExists{sections/num_s_ci.tex}{

}{}       

\usepackage{times}
\usepackage{graphicx}
\usepackage{amsmath}
\usepackage{amssymb}
\usepackage{booktabs}

\definecolor{cvprblue}{rgb}{0.21,0.49,0.74}
\usepackage[pagebackref,breaklinks,colorlinks,allcolors=cvprblue]{hyperref}

\def\confName{CVPR}
\def\confYear{2027}

\title{\texorpdfstring{\textcolor[HTML]{235DCF}{Un}\textcolor[HTML]{3E50CF}{load}\textcolor[HTML]{623DC2}{Be}\textcolor[HTML]{8032B1}{nch}}{UnloadBench}: A Closed-Loop, Ground-Truth-Free Benchmark for\texorpdfstring{\\}{ }Robotic Truck Unloading and Depalletizing}

\makeatletter
\patchcmd{\@maketitle}{\vspace*{24pt}}{\vspace*{10pt}}{}{}
\makeatother
\author{%
Haohua Que$^{1\dagger}$ \quad Yishan Wang$^{2\dagger}$ \quad Haojia Gao$^{1,3\dagger}$ \quad Mingkai Liu$^{4}$ \quad Qian Zhang$^{1}$\\
Aolin You$^{5}$ \quad Rong Zhao$^{1,6}$ \quad Qi Wei$^{1}$ \quad Hua Li$^{2*}$ \quad Fei Qiao$^{1*}$\\[3pt]
{\normalsize $^{1}$Sense Lab, Department of Electronic Engineering, Tsinghua University \quad $^{2}$SENAD}\\
{\normalsize $^{3}$Tsinghua Shenzhen International Graduate School, Tsinghua University \quad $^{4}$Peking University}\\
{\normalsize $^{5}$Beijing Institute of Technology, Zhuhai \quad $^{6}$North University of China}\\[2pt]
\makebox[0pt][c]{\smash{\raisebox{-35pt}{\includegraphics[width=.97\textwidth]{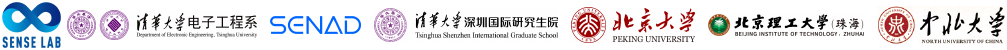}}}}%
\makebox[0pt][c]{{\small $^{\dagger}$Equal contribution \quad $^{*}$Corresponding authors}}%
}
\hypersetup{pdfauthor={Haohua Que, Yishan Wang, Haojia Gao, Mingkai Liu, Qian Zhang, Aolin You, Rong Zhao, Qi Wei, Hua Li, Fei Qiao},
            pdftitle={UnloadBench: A Closed-Loop, Ground-Truth-Free Benchmark for Robotic Truck Unloading and Depalletizing}}

\begin{document}
\maketitle
\IfFileExists{sections/teaser.tex}{
\begin{strip}
  \centering
  \resizebox{\textwidth}{!}{
\begin{tikzpicture}[x=1cm, y=1cm, font=\ubFC, line join=round, text=ubInk]
\useasboundingbox (0,0) rectangle (17.400,10.098);
\definecolor{ubReal}{HTML}{0B2A4A}%
\definecolor{ubSim}{HTML}{2F6BD1}%
\definecolor{tA}{HTML}{EEECF8}%
\definecolor{aA}{HTML}{6C63D9}%
\definecolor{tB}{HTML}{E3F3EE}%
\definecolor{aB}{HTML}{23977A}%
\definecolor{tC}{HTML}{FBF3DF}%
\definecolor{aC}{HTML}{DB9E1E}%
\definecolor{tD}{HTML}{E6EEF8}%
\definecolor{aD}{HTML}{2F6BD1}%
\definecolor{ubVoid}{HTML}{C0392B}%
\node[anchor=south west, inner sep=0] at (0,4.540) {\includegraphics[width=17.400cm]{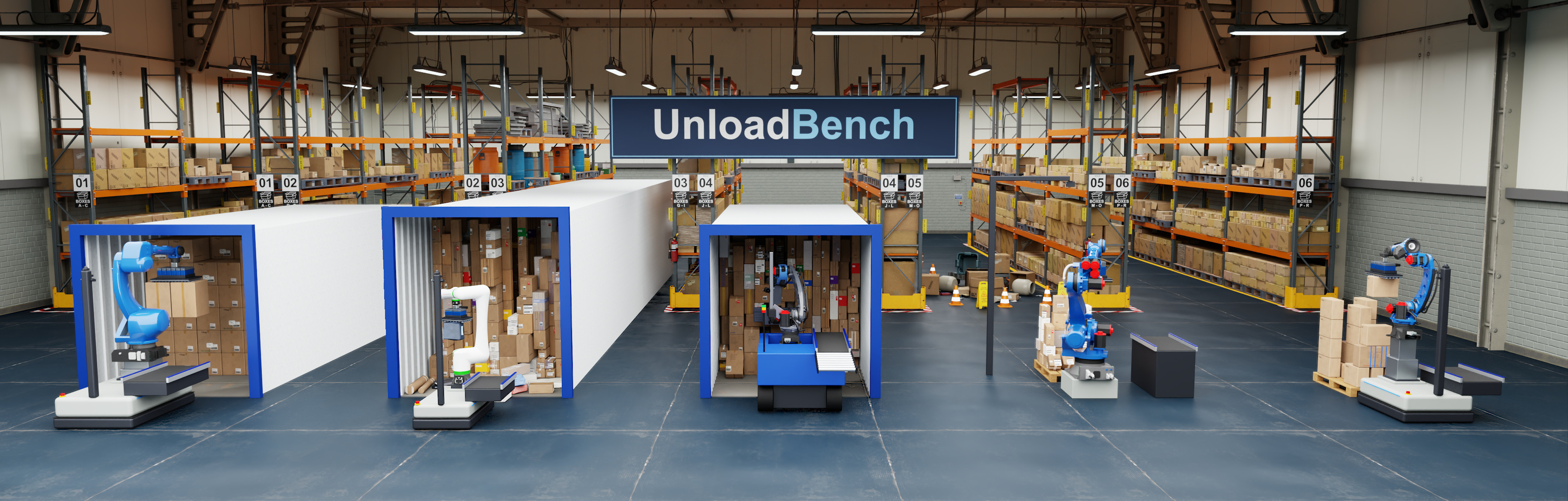}};
\node[anchor=south, fill=ubNavy, fill opacity=0.80, text opacity=1, text=white, inner xsep=1.8pt, inner ysep=1.0pt, align=center, font=\ubFC] at (1.218,4.630) {\textbf{FANUC M-710iD/70}\\box truck};
\node[anchor=south, fill=ubNavy, fill opacity=0.80, text opacity=1, text=white, inner xsep=1.8pt, inner ysep=1.0pt, align=center, font=\ubFC] at (4.978,4.630) {\textbf{FANUC CRX-30iA}\\semi-trailer};
\node[anchor=south, fill=ubNavy, fill opacity=0.80, text opacity=1, text=white, inner xsep=1.8pt, inner ysep=1.0pt, align=center, font=\ubFC] at (8.859,4.630) {\textbf{Commercial unloader}\\box truck};
\node[anchor=south, fill=ubNavy, fill opacity=0.80, text opacity=1, text=white, inner xsep=1.8pt, inner ysep=1.0pt, align=center, font=\ubFC] at (12.465,4.630) {\textbf{FANUC R-2000iC/165F}\\pallet cell};
\node[anchor=south, fill=ubNavy, fill opacity=0.80, text opacity=1, text=white, inner xsep=1.8pt, inner ysep=1.0pt, align=center, font=\ubFC] at (15.790,4.630) {\textbf{FANUC M-20iD/35}\\pallet};
\fill[black, fill opacity=0.50] (0.000,9.558) rectangle ++(4.300,0.400);
\node[anchor=center, inner sep=0, text=white, font=\sffamily\bfseries\fontsize{9.2}{10.6}\selectfont] at (2.150,9.758) {1000 Test Scenes};
\fill[black, fill opacity=0.50] (13.100,9.558) rectangle ++(4.300,0.400);
\node[anchor=center, inner sep=0, text=white, font=\sffamily\bfseries\fontsize{9.2}{10.6}\selectfont] at (15.250,9.758) {Closed-Loop Benchmark};
\fill[black, fill opacity=0.50] (0.000,9.068) rectangle ++(4.300,0.400);
\node[anchor=center, inner sep=0, text=white, font=\sffamily\bfseries\fontsize{9.2}{10.6}\selectfont] at (2.150,9.268) {2 Tasks};
\fill[black, fill opacity=0.50] (13.100,9.068) rectangle ++(4.300,0.400);
\node[anchor=center, inner sep=0, text=white, font=\sffamily\bfseries\fontsize{9.2}{10.6}\selectfont] at (15.250,9.268) {Real-Data Calibrated};
\fill[black, fill opacity=0.50] (0.000,8.578) rectangle ++(4.300,0.400);
\node[anchor=center, inner sep=0, text=white, font=\sffamily\bfseries\fontsize{9.2}{10.6}\selectfont] at (2.150,8.778) {4 Difficulty Tiers};
\fill[black, fill opacity=0.50] (13.100,8.578) rectangle ++(4.300,0.400);
\node[anchor=center, inner sep=0, text=white, font=\sffamily\bfseries\fontsize{9.2}{10.6}\selectfont] at (15.250,8.778) {Physically Valid};
\fill[tA, rounded corners=3pt] (0.000,0.000) rectangle ++(4.300,4.420);
\node[anchor=center, inner sep=0, text=ubInk, font=\sffamily\bfseries\fontsize{9}{10.5}\selectfont] at (2.150,4.150) {Calibrated to Real Data};
\fill[tB, rounded corners=3pt] (4.420,2.270) rectangle ++(8.000,2.150);
\node[anchor=center, inner sep=0, text=ubInk, font=\sffamily\bfseries\fontsize{9}{10.5}\selectfont] at (8.420,4.150) {Closed Loop on the Robot's Own Sensors};
\fill[tC, rounded corners=3pt] (4.420,0.000) rectangle ++(8.000,2.150);
\node[anchor=center, inner sep=0, text=ubInk, font=\sffamily\bfseries\fontsize{9}{10.5}\selectfont] at (8.420,1.880) {5 Robots \ubtimes{} 2 Tasks \ubtimes{} 4 Tiers};
\fill[tD, rounded corners=3pt] (12.540,0.000) rectangle ++(4.860,4.420);
\node[anchor=center, inner sep=0, text=ubInk, font=\sffamily\bfseries\fontsize{9}{10.5}\selectfont] at (14.970,4.150) {Physically Valid and Open};
\node[anchor=north, inner sep=0, text=ubReal, font=\sffamily\bfseries\fontsize{6.6}{7.6}\selectfont] at (1.135,3.820) {real};
\node[anchor=north, inner sep=0, text=ubSim, font=\sffamily\bfseries\fontsize{6.6}{7.6}\selectfont] at (3.165,3.820) {simulated};
\begin{scope}\clip[rounded corners=0.9pt] (0.150,2.595) rectangle ++(1.970,0.985);\node[anchor=south west, inner sep=0] at (0.150,2.595) {\includegraphics[width=1.970cm, height=0.985cm]{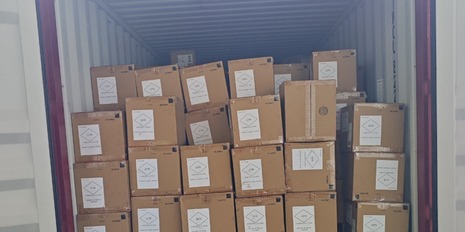}};\end{scope}
\begin{scope}\clip[rounded corners=0.9pt] (2.180,2.595) rectangle ++(1.970,0.985);\node[anchor=south west, inner sep=0] at (2.180,2.595) {\includegraphics[width=1.970cm, height=0.985cm]{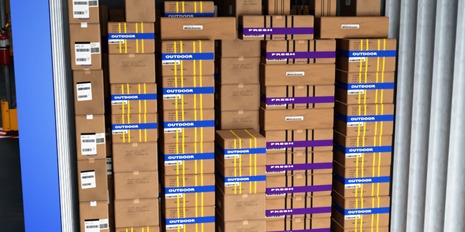}};\end{scope}
\node[anchor=north west, fill=ubNavy, fill opacity=0.72, text opacity=1, text=white, inner xsep=1.8pt, inner ysep=1.0pt, font=\ubFC] at (0.180,3.550) {an orderly load};
\begin{scope}\clip[rounded corners=0.9pt] (0.150,1.550) rectangle ++(1.970,0.985);\node[anchor=south west, inner sep=0] at (0.150,1.550) {\includegraphics[width=1.970cm, height=0.985cm]{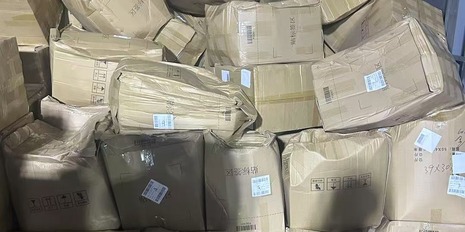}};\end{scope}
\begin{scope}\clip[rounded corners=0.9pt] (2.180,1.550) rectangle ++(1.970,0.985);\node[anchor=south west, inner sep=0] at (2.180,1.550) {\includegraphics[width=1.970cm, height=0.985cm]{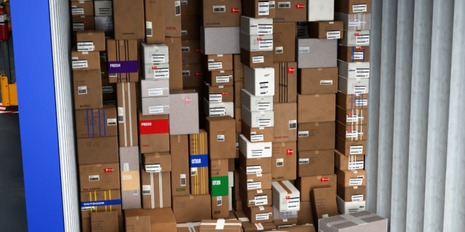}};\end{scope}
\node[anchor=north west, fill=ubNavy, fill opacity=0.72, text opacity=1, text=white, inner xsep=1.8pt, inner ysep=1.0pt, font=\ubFC] at (0.180,2.505) {shifted in transit};
\node[anchor=north, inner sep=0, text=ubInk, font=\sffamily\bfseries\fontsize{6.6}{7.6}\selectfont] at (2.150,1.430) {difficulty: VLM and human experts};
\node[anchor=west, inner sep=0, text=ubReal, font=\sffamily\bfseries\fontsize{6}{6.9}\selectfont] at (0.150,1.105) {real photos};
\node[inner sep=0, text=ubReal, font=\sffamily\bfseries\fontsize{6.4}{7}\selectfont] at (1.420,1.105) {309};
\node[inner sep=0, text=ubReal, font=\sffamily\bfseries\fontsize{6.4}{7}\selectfont] at (2.630,1.105) {226};
\node[inner sep=0, text=ubReal, font=\sffamily\bfseries\fontsize{6.4}{7}\selectfont] at (3.840,1.105) {28};
\node[anchor=west, inner sep=0, text=ubInk, font=\ubFC] at (0.150,0.905) {tier 0};
\draw[white, line width=3.4pt, line cap=round] (1.420,0.905) -- (3.840,0.905);
\draw[ubSky, line width=3.4pt, line cap=round] (1.420,0.905) -- (1.421,0.905);
\fill[white] (1.420,0.905) circle (0.030);
\node[anchor=west, inner sep=0, text=ubInk, font=\ubFC] at (0.150,0.735) {tier 1};
\draw[white, line width=3.4pt, line cap=round] (1.420,0.735) -- (3.840,0.735);
\draw[ubAzure, line width=3.4pt, line cap=round] (1.420,0.735) -- (2.631,0.735);
\fill[white] (2.630,0.735) circle (0.030);
\node[anchor=west, inner sep=0, text=ubInk, font=\ubFC] at (0.150,0.565) {tier 2};
\draw[white, line width=3.4pt, line cap=round] (1.420,0.565) -- (3.840,0.565);
\draw[ubRoyal, line width=3.4pt, line cap=round] (3.840,0.565) -- (3.841,0.565);
\fill[white] (3.840,0.565) circle (0.030);
\node[anchor=west, inner sep=0, text=ubInk, font=\ubFC] at (0.150,0.395) {tier 3};
\draw[white, line width=3.4pt, line cap=round] (1.420,0.395) -- (3.840,0.395);
\draw[ubDeep, line width=3.4pt, line cap=round] (2.630,0.395) -- (3.841,0.395);
\fill[white] (3.840,0.395) circle (0.030);
\node[anchor=north, inner sep=0, text=ubSteel, font=\ubFC] at (1.420,0.305) {1 easy};
\node[anchor=north, inner sep=0, text=ubSteel, font=\ubFC] at (2.630,0.305) {2};
\node[anchor=north, inner sep=0, text=ubSteel, font=\ubFC] at (3.840,0.305) {3};
\node[anchor=south, inner sep=0, text=aB, font=\sffamily\bfseries\fontsize{6.6}{7.6}\selectfont] at (6.024,3.518) {sensor streams in};
\node[anchor=south, inner sep=0, text=aB, font=\sffamily\bfseries\fontsize{6.6}{7.6}\selectfont] at (10.134,3.518) {the physics answers one simulated pull};
\begin{scope}\clip[rounded corners=0.9pt] (4.570,2.390) rectangle ++(1.424,1.068);\node[anchor=south west, inner sep=0] at (4.570,2.390) {\includegraphics[width=1.424cm, height=1.068cm]{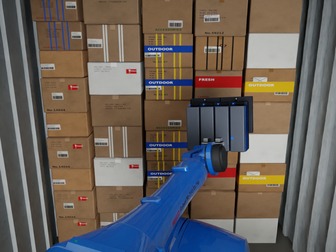}};\end{scope}
\node[anchor=south west, fill=ubNavy, fill opacity=0.80, text opacity=1, text=white, inner xsep=1.8pt, inner ysep=1.0pt, font=\ubFC] at (4.600,2.420) {RGB};
\begin{scope}\clip[rounded corners=0.9pt] (6.054,2.390) rectangle ++(1.424,1.068);\node[anchor=south west, inner sep=0] at (6.054,2.390) {\includegraphics[width=1.424cm, height=1.068cm]{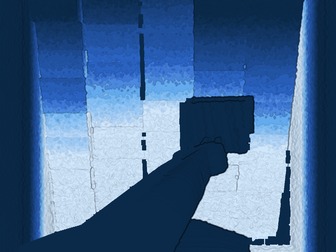}};\end{scope}
\node[anchor=south west, fill=ubNavy, fill opacity=0.80, text opacity=1, text=white, inner xsep=1.8pt, inner ysep=1.0pt, font=\ubFC] at (6.084,2.420) {depth};
\fill[aB] (7.548,2.869) -- (7.708,2.869) -- (7.708,2.814) -- (7.868,2.924) -- (7.708,3.034) -- (7.708,2.979) -- (7.548,2.979) -- cycle;
\begin{scope}\clip[rounded corners=0.9pt] (7.938,2.390) rectangle ++(1.424,1.068);\node[anchor=south west, inner sep=0] at (7.938,2.390) {\includegraphics[width=1.424cm, height=1.068cm]{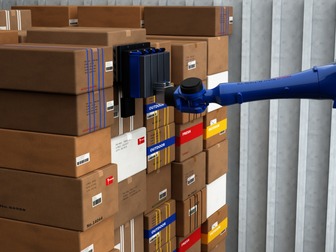}};\end{scope}
\node[anchor=south west, fill=ubNavy, fill opacity=0.80, text opacity=1, text=white, inner xsep=1.8pt, inner ysep=1.0pt, font=\ubFC] at (7.968,2.420) {0\,s};
\begin{scope}\clip[rounded corners=0.9pt] (9.422,2.390) rectangle ++(1.424,1.068);\node[anchor=south west, inner sep=0] at (9.422,2.390) {\includegraphics[width=1.424cm, height=1.068cm]{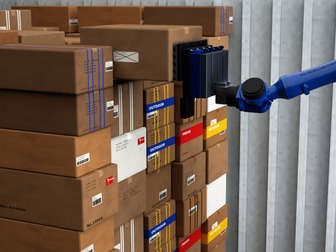}};\end{scope}
\node[anchor=south west, fill=ubNavy, fill opacity=0.80, text opacity=1, text=white, inner xsep=1.8pt, inner ysep=1.0pt, font=\ubFC] at (9.452,2.420) {3\,s};
\begin{scope}\clip[rounded corners=0.9pt] (10.906,2.390) rectangle ++(1.424,1.068);\node[anchor=south west, inner sep=0] at (10.906,2.390) {\includegraphics[width=1.424cm, height=1.068cm]{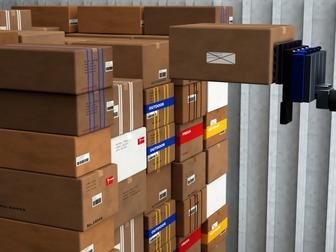}};\end{scope}
\node[anchor=south west, fill=ubNavy, fill opacity=0.80, text opacity=1, text=white, inner xsep=1.8pt, inner ysep=1.0pt, font=\ubFC] at (10.936,2.420) {8\,s};
\begin{scope}\clip[rounded corners=0.9pt] (4.570,0.560) rectangle ++(1.252,0.925);\node[inner sep=0] at (5.093,0.965) {\includegraphics[width=2.056cm]{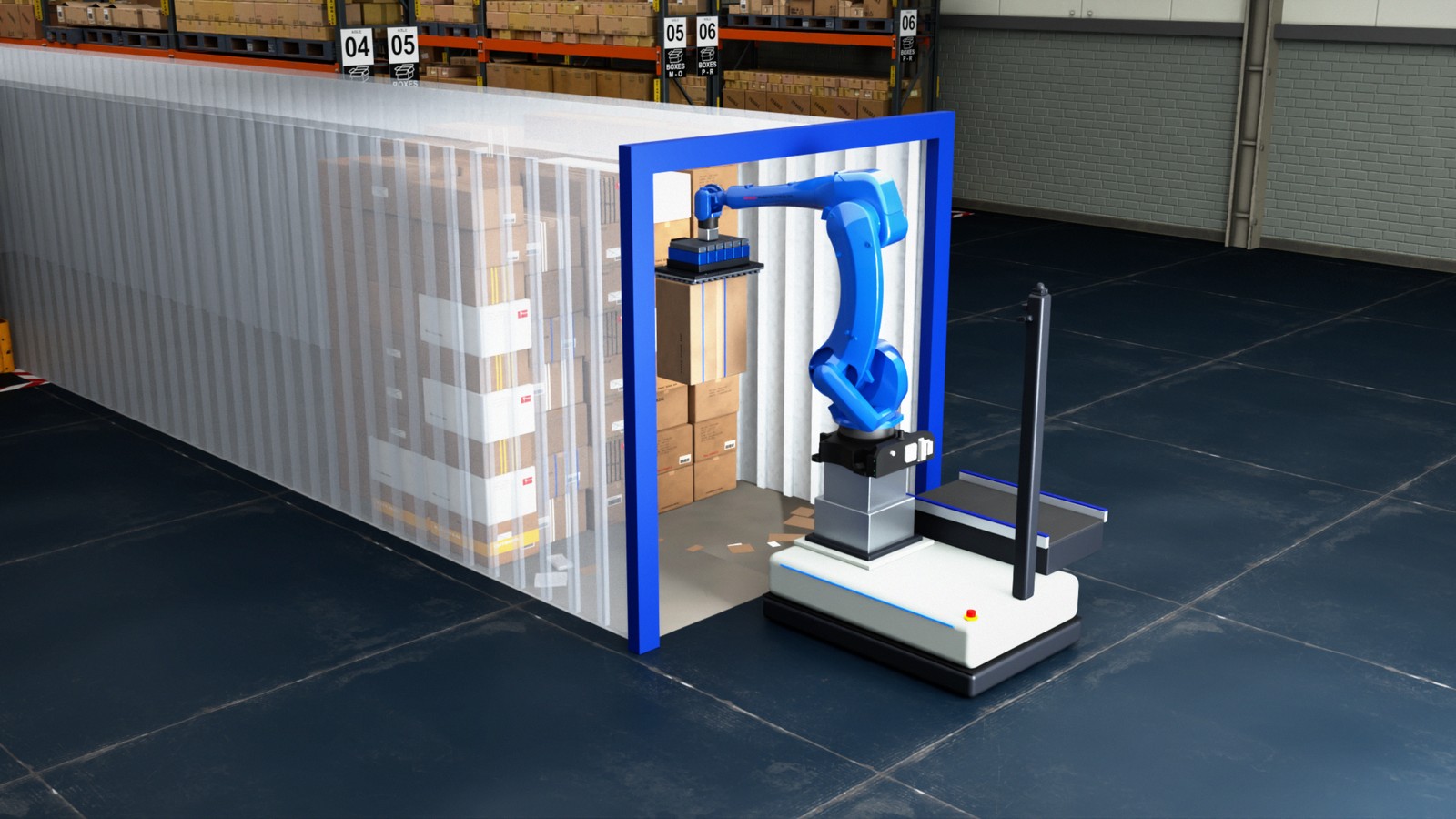}};\end{scope}
\node[anchor=north, inner sep=0, text=ubInk, font=\sffamily\bfseries\fontsize{6.6}{7.6}\selectfont] at (5.196,0.500) {M-710iD/70};
\node[anchor=north, inner sep=0, text=ubSteel, font=\ubFC] at (5.196,0.275) {semi-trailer};
\begin{scope}\clip[rounded corners=0.9pt] (5.882,0.560) rectangle ++(1.131,0.925);\node[inner sep=0] at (6.256,1.183) {\includegraphics[width=2.384cm]{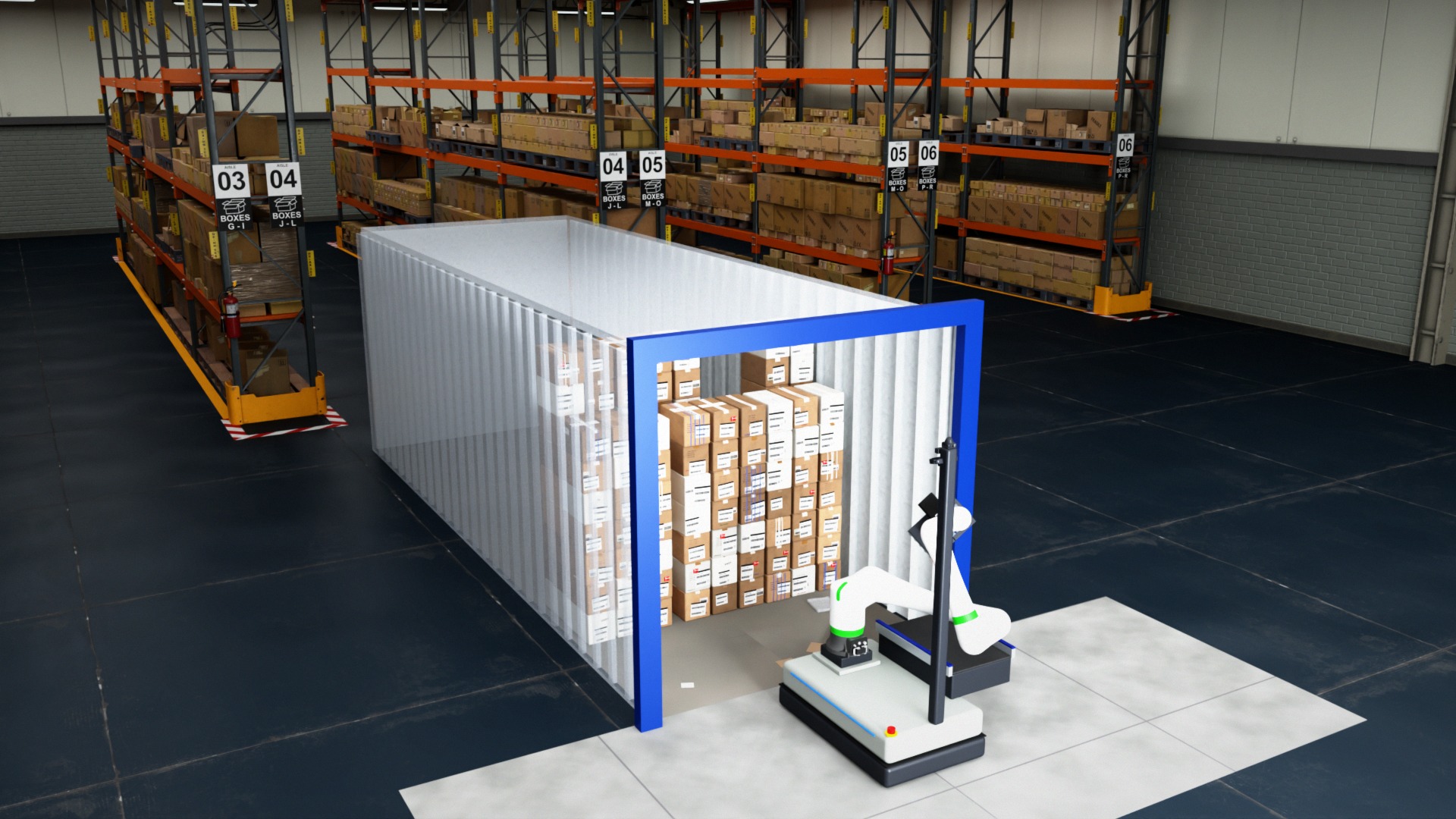}};\end{scope}
\node[anchor=north, inner sep=0, text=ubInk, font=\sffamily\bfseries\fontsize{6.6}{7.6}\selectfont] at (6.447,0.500) {CRX-30iA};
\node[anchor=north, inner sep=0, text=ubSteel, font=\ubFC] at (6.447,0.275) {box truck};
\begin{scope}\clip[rounded corners=0.9pt] (7.072,0.560) rectangle ++(1.626,0.925);\node[inner sep=0] at (7.984,1.115) {\includegraphics[width=3.289cm]{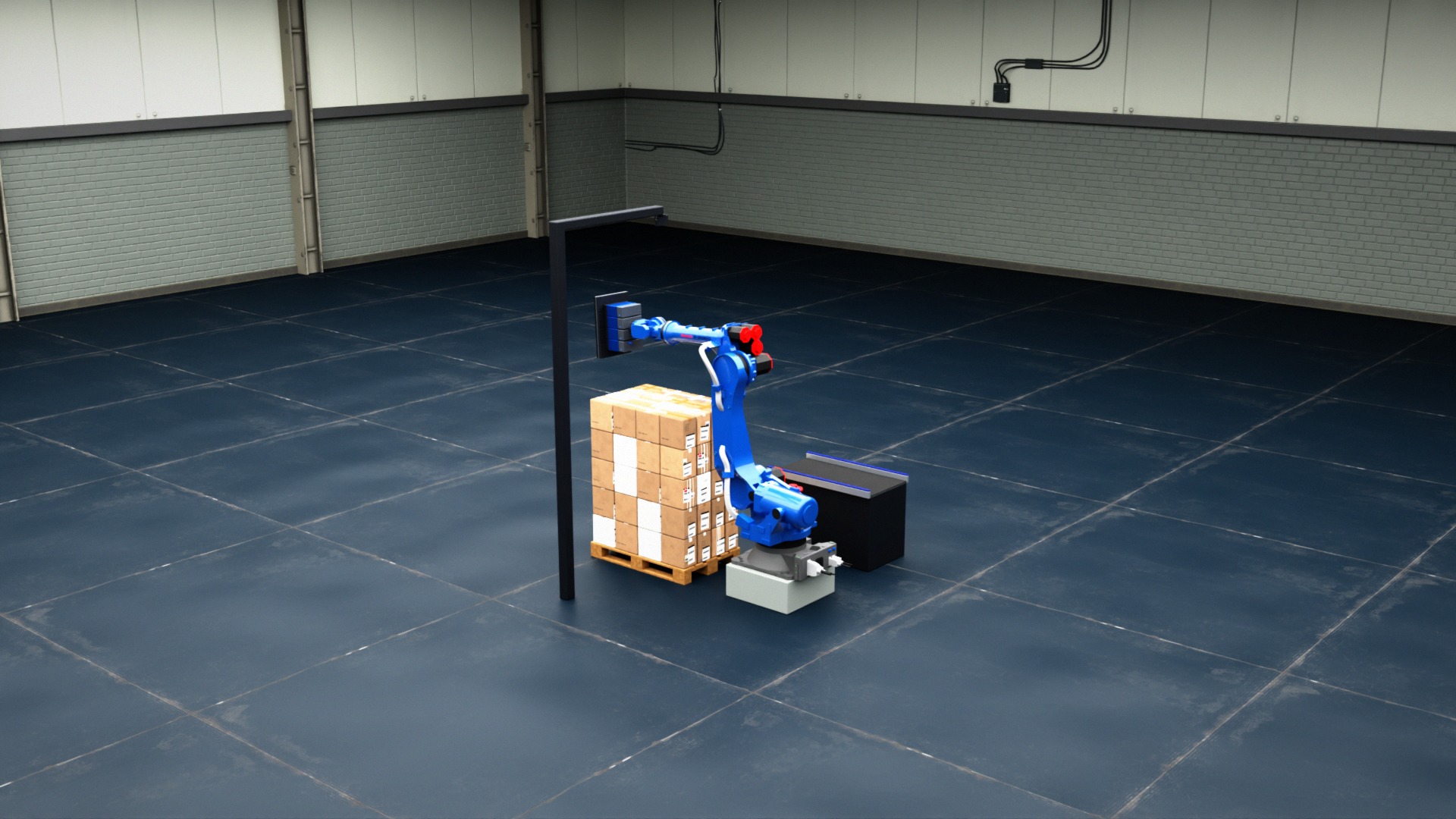}};\end{scope}
\node[anchor=north, inner sep=0, text=ubInk, font=\sffamily\bfseries\fontsize{6.6}{7.6}\selectfont] at (7.885,0.500) {R-2000iC/165F};
\node[anchor=north, inner sep=0, text=ubSteel, font=\ubFC] at (7.885,0.275) {pallet cell};
\begin{scope}\clip[rounded corners=0.9pt] (8.758,0.560) rectangle ++(1.131,0.925);\node[inner sep=0] at (9.011,1.058) {\includegraphics[width=3.124cm]{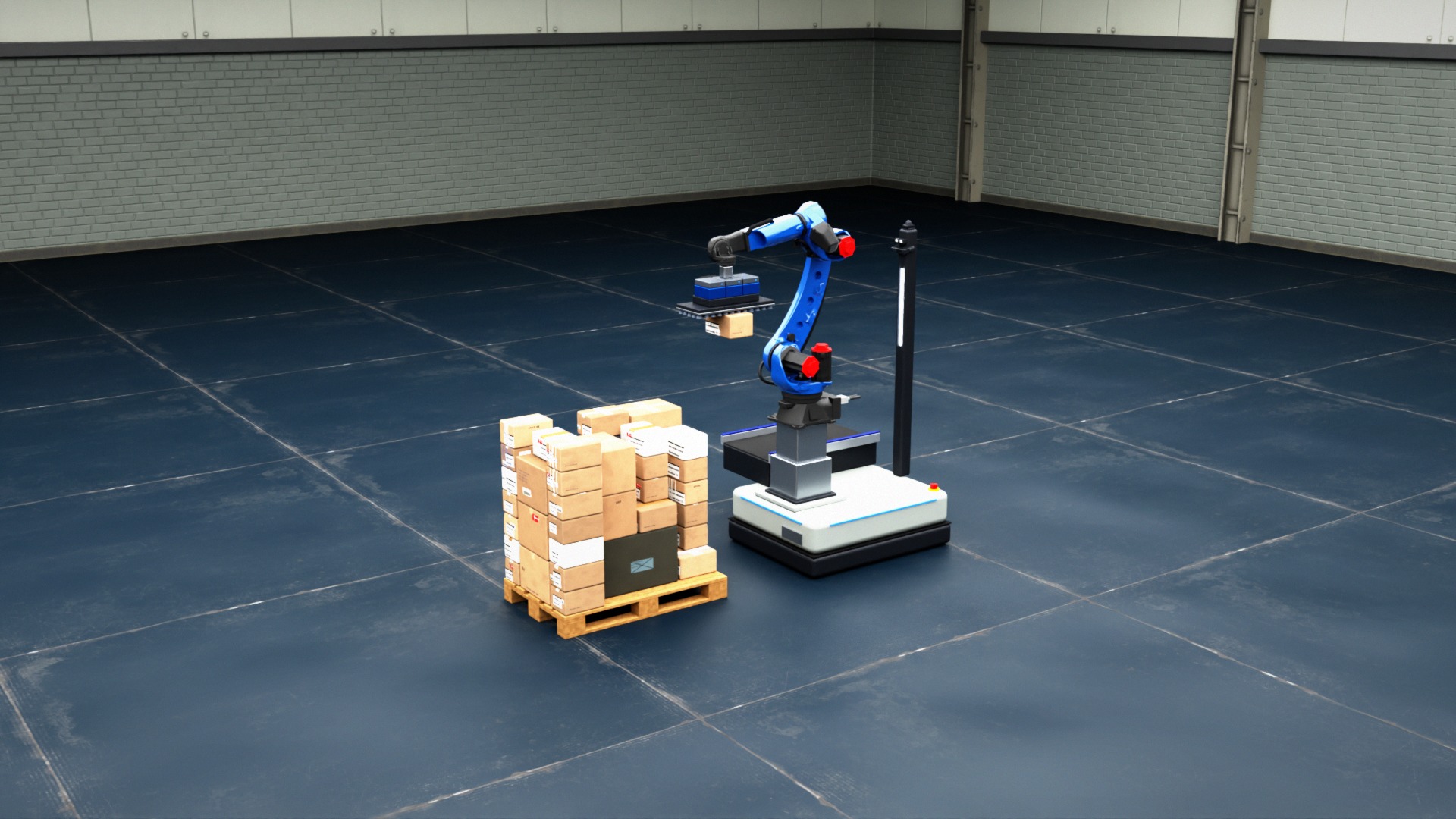}};\end{scope}
\node[anchor=north, inner sep=0, text=ubInk, font=\sffamily\bfseries\fontsize{6.6}{7.6}\selectfont] at (9.323,0.500) {M-20iD/35};
\node[anchor=north, inner sep=0, text=ubSteel, font=\ubFC] at (9.323,0.275) {pallet};
\begin{scope}\clip[rounded corners=0.9pt] (9.949,0.560) rectangle ++(1.131,0.925);\node[inner sep=0] at (10.258,1.161) {\includegraphics[width=2.138cm]{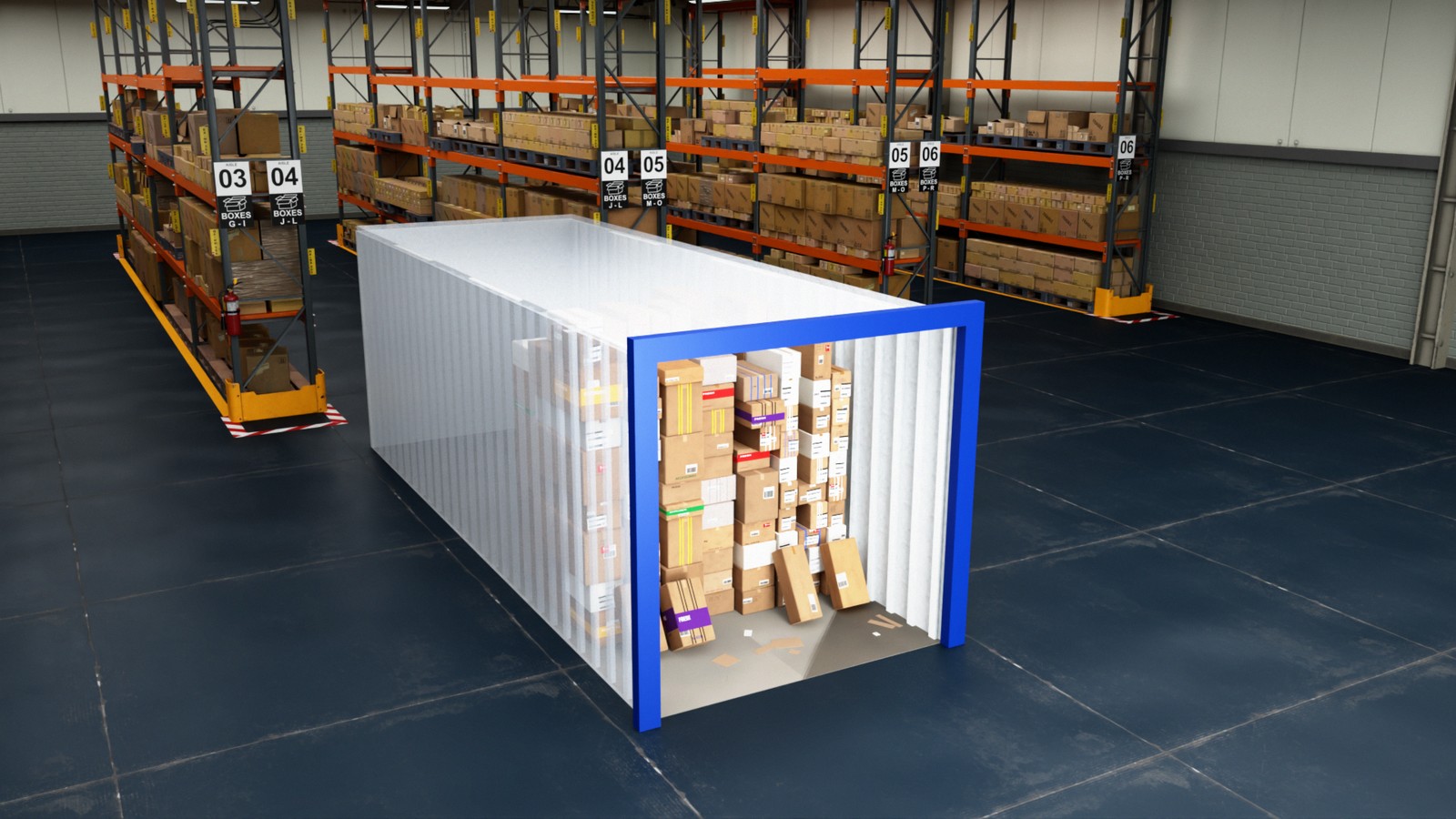}};\end{scope}
\node[anchor=north, inner sep=0, text=ubInk, font=\sffamily\bfseries\fontsize{6.6}{7.6}\selectfont] at (10.514,0.500) {tier 2};
\node[anchor=north, inner sep=0, text=ubSteel, font=\ubFC] at (10.514,0.275) {box truck};
\begin{scope}\clip[rounded corners=0.9pt] (11.139,0.560) rectangle ++(1.131,0.925);\node[inner sep=0] at (11.660,1.085) {\includegraphics[width=2.220cm]{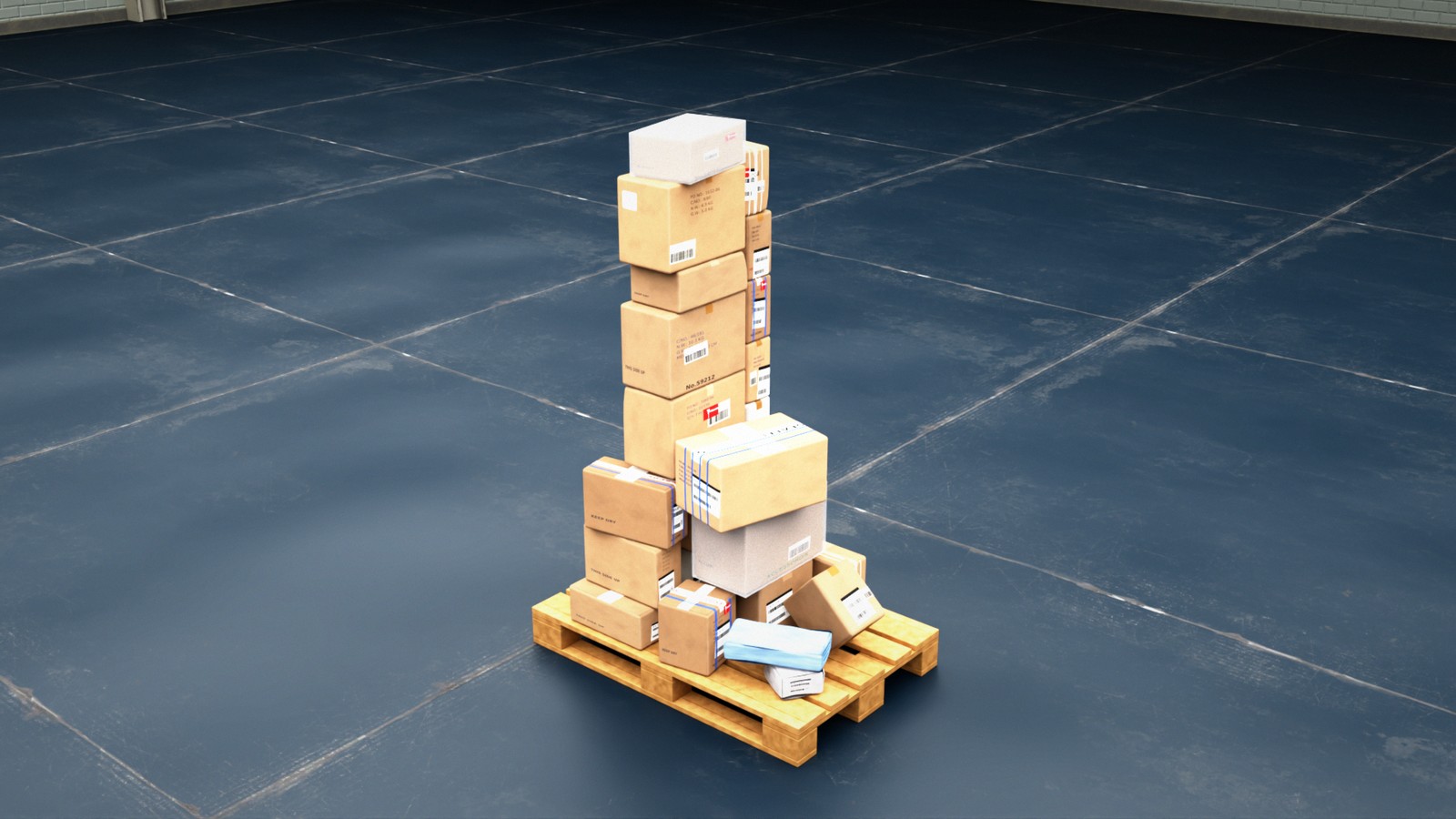}};\end{scope}
\node[anchor=north, inner sep=0, text=ubInk, font=\sffamily\bfseries\fontsize{6.6}{7.6}\selectfont] at (11.705,0.500) {tier 3};
\node[anchor=north, inner sep=0, text=ubSteel, font=\ubFC] at (11.705,0.275) {pallet};
\begin{scope}\clip[rounded corners=0.9pt] (12.690,1.970) rectangle ++(4.560,1.850);\node[anchor=south west, inner sep=0] at (12.690,1.970) {\includegraphics[width=4.560cm, height=1.850cm]{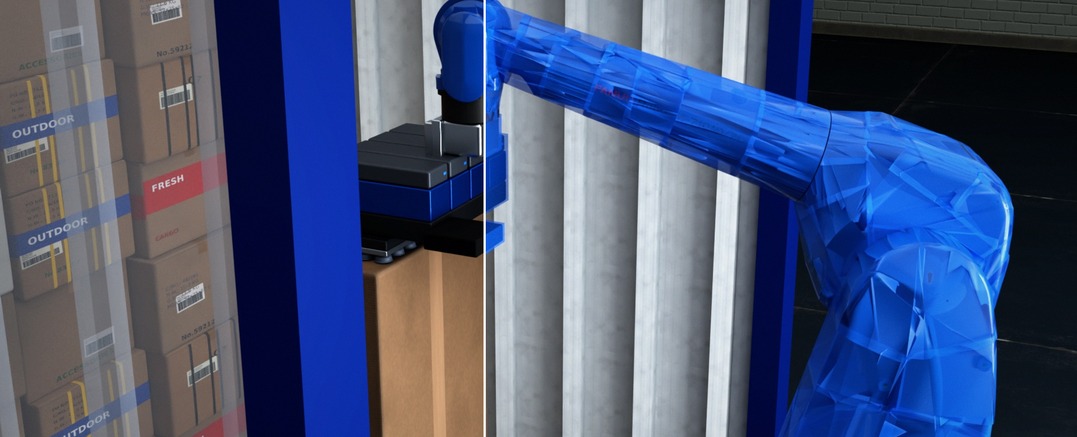}};\end{scope}
\node[anchor=north west, fill=ubNavy, fill opacity=0.80, text opacity=1, text=white, inner xsep=1.8pt, inner ysep=1.0pt, font=\ubFC] at (12.730,3.780) {render};
\node[anchor=north east, fill=aD, fill opacity=0.85, text opacity=1, text=white, inner xsep=1.8pt, inner ysep=1.0pt, font=\ubFC] at (17.210,3.780) {collision bodies};
\node[anchor=south, fill=ubVoid, fill opacity=0.88, text opacity=1, text=white, inner xsep=1.8pt, inner ysep=1.0pt, font=\ubFC] at (14.970,2.020) {deeper than 5\,mm at any step voids a run};
\ubIco{plug}{12.830}{1.670}{0.135}{aD}
\node[anchor=west, inner sep=0, text=ubInk, font=\ubFC] at (13.050,1.675) {\textbf{Plug-in robots}\quad \textcolor{ubSteel}{any URDF and YAML}};
\ubIco{data}{12.830}{1.340}{0.135}{aD}
\node[anchor=west, inner sep=0, text=ubInk, font=\ubFC] at (13.050,1.345) {\textbf{Frozen test splits}\quad \textcolor{ubSteel}{full 1,000, mini 160}};
\ubIco{lock}{12.830}{1.010}{0.135}{aD}
\node[anchor=west, inner sep=0, text=ubInk, font=\ubFC] at (13.050,1.015) {\textbf{Sandboxed systems}\quad \textcolor{ubSteel}{sensor streams only}};
\ubIco{chart}{12.830}{0.680}{0.135}{aD}
\node[anchor=west, inner sep=0, text=ubInk, font=\ubFC] at (13.050,0.685) {\textbf{Leaderboard}\quad \textcolor{ubSteel}{UBS and eCPH}};
\ubIco{truck}{12.830}{0.350}{0.135}{aD}
\node[anchor=west, inner sep=0, text=ubInk, font=\ubFC] at (13.050,0.355) {\textbf{UnloadBench-Real}\quad \textcolor{ubSteel}{frames and wall data}};
\end{tikzpicture}%
}
  \captionsetup{hypcap=false}
  \captionof{figure}{\textbf{\bench: closed-loop truck unloading and depalletizing in simulation, calibrated to real deployments.} Top: five stations at work in one warehouse hall, each a separate path-traced run of the benchmark, composited by depth. Bottom, from the left: real truck loads beside test scenes of matching difficulty, and the difficulty, rated by a vision-language model and human experts from 1 (one or two carton sizes, aligned and tight) through 2 (several sizes or a stepped face) and 3 (many sizes, irregular, tilted cartons) to 4 (collapsed or chaotic piles), which no photo and no tier reaches: the number of real truck photos at each rating (102 photos) and the median and range of each tier; what a system receives (the mast camera's RGB and depth) and how the simulation answers one pull; the robots, tasks and tiers; a render beside the same moment's collision bodies, the 5\,mm validity rule, and what the benchmark releases. See supplementary video.}
  \captionsetup{hypcap=true}
  \label{fig:teaser}
  \vspace{-2mm}%
\end{strip}
}{}

\begin{abstract}
Robots that unload trucks and depalletize mixed loads, the last 20 meters of parcel logistics, bring embodied AI into industry, yet there is no common way to compare them: perception is scored on photo datasets, and complete systems are reported by their makers as pick rates on
private sites. We introduce \bench, to our knowledge the first benchmark in which complete systems for these tasks,
from perception to motion, unload mixed loads in closed loop. A system drives a plugin robot, which a maker can replace with its own to check a design, through frozen physics
scenes, receives sensor streams, proprioception and the shipment's manifest but never ground truth, and is scored only on what the simulator
verifies. A benchmark-side ledger counts delivered, disturbed and
damaged items and checks the system's own claims. An episode is void if the robot or its load penetrates the
carrier, the conveyor or the robot itself by more than 5\,mm or if the robot would tip over; a carton it presses in by
more than 5\,mm or beyond 2.5\,kN counts as damaged. The
1{,}000 test scenes cover containers, trailers, box trucks and pallets in four difficulty tiers. Their loads are
generated from site photos and delivery records of a commercial unloader's deployments, rendered photorealistically,
and compared with 1{,}125 of its reviewed picks and 9{,}387 picks by human workers. We evaluate a privileged
oracle, a perception-only reference stack, a vision-language-model (VLM) picker, two end-to-end policies ($\pi_{0.5}$ and ACT) and our dual
world model, which ranks candidate picks by their predicted outcomes and effects on the rest of the load.
Under the same pick executor the oracle reaches an UnloadBench Score (\ubs) of \uOrTAllR{} on trucks and \uOrPAllR{} on
pallets; the perception-based systems fall far behind on trucks, where the wall hides the load (ours \uOursTAllR, the
reference stack \uRefTAllR), and less on pallets seen from above (\uOursPAllR{} and \uRefPAllR), and the end-to-end
policies deliver almost nothing. Scores of single picks compress
these gaps, which the whole job reveals.
\end{abstract}

\section{Introduction}\label{sec:intro}

Unloading trucks and depalletizing mixed loads are the last 20 meters of parcel logistics, between a truck's load and the
sorting conveyor, and they are still worked mostly by hand: a worker lifts hundreds of cartons an hour inside a hot,
cramped trailer. They are also a demanding test of embodied AI in industry: a robot must perceive a cluttered wall, act
on heavy cartons that touch their neighbors, and keep going for hundreds of picks. Research systems have targeted truck
and container unloading for a decade~\cite{stoyanov2016heavy,doliotis2016truck}, mobile unloading robots are now sold
commercially~\cite{pace_spectrum,anyware_seed}, and depalletizing cells for mixed loads are
common~\cite{valero2025depal}. Yet published methods are few, and neither a simulation platform nor a benchmark tests
them on realistic loads. To choose, improve or trust a system, one has to compare it with others on the same loads;
today this is not possible.

The comparison is hard because every pick changes the scene: pulling out one carton can drag a neighbor off the wall
or bring down the column above it, and the next pick starts from what is left. How well a system unloads is a property
of the whole job, not of one detection or grasp. Existing evaluations each capture part of this job. Perception benchmarks score photographs, of carton
walls~\cite{lscd} or of single grasp and suction poses~\cite{fang2020graspnet,cao2021suctionnet,mahler2017dexnet}, and
cannot tell whether a correctly detected face is safe to pick. Complete systems are reported by their makers as cases
per hour on private sites~\cite{pace_spectrum,pace_anyware}. Simulation benchmarks evaluate manipulation in closed
loop~\cite{rlbench,maniskill,behavior,calvin,harrison2018ariac}, but they score task completion, often with access to
ground truth, and take the physics behind a success as given; the simulated unloading tasks we know of stack identical
cubes~\cite{giammarino2023unloading} or give the policy the packages'
positions~\cite{sferrazza2024humanoidbench}; driving moved to closed loop once open-loop metrics misranked
planners~\cite{dauner2023parting,nuplan,bench2drive}.

For unloading, closed-loop simulation alone is not enough. A system that reshapes its scene can claim a delivery that
never reached the conveyor, and a simulated carton struck at kilonewtons stays whole and pickable. Three questions
therefore remain open: whether success on single picks predicts performance over a whole job, how far today's systems
are from what their robots physically allow, and how much of a simulated score rests on actions that no real robot
could perform. Answering them requires the whole loop, a verifier that does not trust the system under test, and a
validity audit that voids what a real robot could not do and charges what a real load would not survive.

We present \bench, a closed-loop benchmark for robotic truck unloading and depalletizing (Fig.~\ref{fig:teaser}). To our knowledge, it is the first benchmark in which complete systems for these tasks unload mixed loads in closed
loop, and the first closed-loop manipulation benchmark that audits every frame for penetration and tip-over and voids
an episode that fails the audit. A complete system, from perception to motion, drives a robot described by a
plugin through frozen physics scenes, observes only its sensors, proprioception and the shipment's manifest, and is scored on what the
benchmark counts from ground truth, every claim of the system checked against it. As the robot is a plugin of its
arm, base, gripper and sensors, a maker can import its own robot and check a design on the same scenes before
building it: the oracle's ceiling ranks our extension robots before any system runs (Sec.~\ref{sec:private}). Single picks do not predict the job: on trucks our dual world model delivers \pctYieldOursOrT\,\% of the oracle's items per
pick but reaches \pctOursOrT\,\% of its \ubs, the reference stack \pctYieldRefOrT\,\% and \pctRefOrT\,\%. The
perception-based systems are far from what their robots allow wherever the load is occluded: on trucks the best of them
reaches \pctOursOrT\,\% of the oracle's \ubs and \pctOursOrTHard\,\% on the two hardest tiers, on pallets seen from
above \pctOursOrP\,\%. Finally, \nVoidPickLevel{} of the pick-level systems' \nPickLevel{} episodes rest on actions a
real robot could not perform, whereas the end-to-end policies press cartons in or crush them in \pressEtoELo{} to
\pressEtoEHi\,\% of their episodes. We contribute:
\begin{enumerate}
\item \textbf{A verified closed loop.} Systems act on sensor data alone, through pick-level or low-level actions;
outcomes and claims are verified by the benchmark, and physical validity is a condition for any score
(Secs.~\ref{sec:protocol} and~\ref{sec:metrics}).
\item \textbf{Grounded scenes.} 1{,}000 frozen test scenes of trucks and pallets in four tiers, generated from a
commercial unloader's site photos and delivery records and compared with 1{,}125 of its reviewed picks and 9{,}387 human
picks (Secs.~\ref{sec:gen} and~\ref{sec:real}).
\item \textbf{An open evaluation.} Robot plugins, to import one's own robot and check its design, the pick executor, the audit, the scoring and six systems, from a
privileged oracle to end-to-end policies, released with every episode record and the training data (Secs.~\ref{sec:baselines}
to~\ref{sec:concl}).
\end{enumerate}

\section{Related work}\label{sec:related}

\textbf{Industrial manipulation.} ARIAC~\cite{harrison2018ariac,downs2021ariac} scores kitting and assembly systems in a
simulated factory on how they complete their orders, Factory~\cite{narang2022factory} and
IndustReal~\cite{tang2023industreal} simulate contact-rich assembly, ARMBench~\cite{mitash2023armbench} evaluates
perception for warehouse picking on images from a production workcell, and RoboBPP~\cite{wang2025robobpp} scores
online packing, which builds a load instead of taking one apart. Unloading itself has been simulated only in reduced
form: Giammarino et al.~\cite{giammarino2023unloading} train a controller on a stack of 42 identical cubes, R\"udiger et al.~\cite{rudiger2026container} learn a picking order among rigid cartons with no robot or sensors, and in the
truck task of HumanoidBench~\cite{sferrazza2024humanoidbench} a humanoid moves packages whose positions it observes.
SCD~\cite{lscd} annotates 250{,}000 carton instances in warehouse and web photographs, and
GraspNet-1Billion~\cite{fang2020graspnet}, SuctionNet-1Billion~\cite{cao2021suctionnet} and
Dex-Net~2.0~\cite{mahler2017dexnet} score or plan one grasp at a time; none of them tells whether a detected face is
safe to pick. Unloading systems are evaluated on their own
loads~\cite{stoyanov2016heavy,doliotis2016truck,fromm2016damage,doernbach2019mental,islam2020truck,das2021truck,valero2025depal}, vendors report their own
rates~\cite{pace_spectrum,pace_anyware}, and the Amazon Picking Challenge~\cite{correll2018apc} evaluated each team
once, on site. \bench uses carton photographs only to build walls and evaluates perception through its effect on the
whole job.

\textbf{Closed-loop benchmarks.} RLBench~\cite{rlbench}, Meta-World~\cite{yu2019metaworld} and
robosuite~\cite{zhu2020robosuite} pose short tabletop tasks; CALVIN~\cite{calvin} and LIBERO~\cite{liu2023libero}
chain them into long horizons; ManiSkill3~\cite{maniskill} adds GPU-parallel simulation and many robots,
BEHAVIOR-1K~\cite{behavior} household activities, and RoboDojo~\cite{chen2026robodojo} real evaluation. They score
binary task success, take contacts as given, and often let policies observe ground truth. Driving went further:
after open-loop metrics were shown to misrank planners~\cite{dauner2023parting,li2024egostatus},
nuPlan~\cite{nuplan} and the CARLA-based~\cite{dosovitskiy2017carla} Bench2Drive~\cite{bench2drive} moved to
closed-loop simulation and NAVSIM~\cite{navsim} to a short non-reactive one. A vehicle, however, avoids its
surroundings instead of reshaping them; \bench carries the lesson over to a load that changes with every pick.

\textbf{Physical validity.} Optimized policies exploit simulator bugs~\cite{lehman2020surprising}, and interpenetration
is a standard plausibility measure in hand-object reconstruction~\cite{hasson2019obman}. GPU simulators (Isaac
Lab~\cite{nvidia2025isaaclab,mittal2023orbit}, SAPIEN~\cite{xiang2020sapien}, Habitat~2.0~\cite{szot2021habitat2})
make closed-loop evaluation at scale feasible, but their solvers tolerate small overlaps, and a rigid carton never
breaks. Some benchmarks fail an episode when the contact force on the robot exceeds a
limit~\cite{szot2021habitat2,shukla2025mshab}; SimuGuard~\cite{zhou2026simuguard} audits episodes at every physics
step but leaves the scores unchanged, and SimplerEnv~\cite{li2024simpler} shows that simulation can track the ranking
of real policies when the scenes match the real setups. To our knowledge, no closed-loop manipulation benchmark voids
an episode for penetration or for a robot that would tip over. \bench audits every frame, bounds the force on each carton by the compression strength of corrugated
boxes~\cite{mckee1963compression}, and compares failure modes with reviewed picks of a commercial unloader
(Tab.~\ref{tab:compare}).

\begin{table}[t]\centering\footnotesize\setlength{\tabcolsep}{3pt}\renewcommand{\arraystretch}{0.86}
\caption{\bench against related benchmarks. CL: closed loop; GTF: no ground truth for the system, claims verified;
Val.: physical validity audit; Real: calibrated or compared with real deployments; Emb.: several robots; Train:
training data released; (\cmark): non-reactive simulation (NAVSIM) or stability of the load only (RoboBPP). Gray: venue.}\label{tab:compare}
\fitcols{\columnwidth}{6}{\begin{tabular}{l*{6}{w{c}{\ubcolw}}}\toprule
Benchmark & CL & GTF & Val. & Real & Emb. & Train \\\midrule
\grouprow{7}{Manipulation in simulation}
RLBench~\cite{rlbench}\venue{RA-L 2020} & \cmark & \xmark & \xmark & \xmark & \cmark & \cmark \\
ManiSkill3~\cite{maniskill}\venue{RSS 2025} & \cmark & \xmark & \xmark & \cmark & \cmark & \cmark \\
BEHAVIOR-1K~\cite{behavior}\venue{CoRL 2022} & \cmark & \xmark & \xmark & \cmark & \cmark & \cmark \\
SimplerEnv~\cite{li2024simpler}\venue{CoRL 2024} & \cmark & \cmark & \xmark & \cmark & \cmark & \xmark \\\midrule
\grouprow{7}{Unloading and packing}
Giammarino et al.~\cite{giammarino2023unloading}\venue{arXiv 2023} & \cmark & \cmark & \xmark & \xmark & \xmark & \xmark \\
HumanoidBench~\cite{sferrazza2024humanoidbench}\venue{RSS 2024} & \cmark & \xmark & \xmark & \xmark & \cmark & \xmark \\
RoboBPP~\cite{wang2025robobpp}\venue{arXiv 2025} & \cmark & \xmark & (\cmark) & \cmark & \xmark & \cmark \\\midrule
\grouprow{7}{Perception for logistics}
SCD~\cite{lscd}\venue{Sensors 2022} & \xmark & \na & \na & \cmark & \na & \cmark \\
GraspNet~\cite{fang2020graspnet}\venue{CVPR 2020} & \xmark & \na & \na & \cmark & \xmark & \cmark \\
SuctionNet~\cite{cao2021suctionnet}\venue{RA-L 2021} & \xmark & \na & \na & \cmark & \xmark & \cmark \\\midrule
\grouprow{7}{Planning for driving}
nuPlan~\cite{nuplan}\venue{arXiv 2021} & \cmark & \xmark & \xmark & \cmark & \na & \cmark \\
Bench2Drive~\cite{bench2drive}\venue{NeurIPS 2024} & \cmark & \cmark & \xmark & \xmark & \na & \cmark \\
NAVSIM~\cite{navsim}\venue{NeurIPS 2024} & (\cmark) & \cmark & \xmark & \cmark & \na & \cmark \\\midrule
\rowcolor{ubOursBg}\bench (ours) & \cmark & \cmark & \cmark & \cmark & \cmark & \cmark \\\bottomrule
\end{tabular}}
\vspace{-3pt}
\end{table}

\section{\bench}\label{sec:bench}
\IfFileExists{sections/fig_pipeline.tex}{
\begin{figure*}[t]
  \centering
  \input{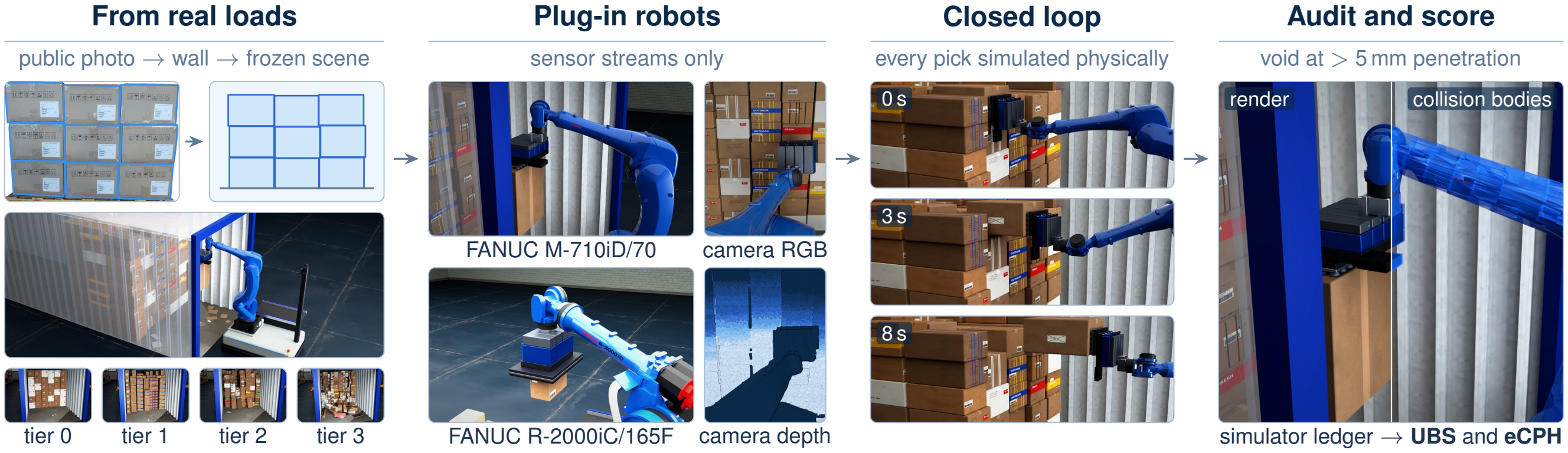}
  \caption{\textbf{Overview of \bench.} Scenes are generated in four tiers, from uniform loads (tier~0) to loads that shifted in transit (tier~3), and frozen; about half of the tier-1 to tier-3 truck scenes, as here, are built from carton walls reconstructed from public photographs~\cite{lscd}. A robot is a plugin (here the main track's M-710iD/70 and R-2000iC/165F); the system under test sees only its sensor streams, joint states and the manifest and acts in closed loop, every pick simulated physically (one pick at 0, 3 and 8\,s). Every step is audited: a penetration deeper than 5\,mm voids the episode, and a ledger kept from ground truth gives \ubs and \ecph.}
  \label{fig:overview}
  \vspace{-4pt}
\end{figure*}
}{}

\bench follows four principles (Fig.~\ref{fig:overview}). \emph{Closed loop:} every pick changes the load, so a system
is scored on the whole job. \emph{Ground-truth-free and verified:} a system sees only its sensors and the manifest, while the benchmark
counts outcomes from ground truth and checks every claim. \emph{Physically valid:} a score earned by
pushing through a carton is no score. \emph{Grounded:} scenes, outcomes and behavior are compared with real
deployments. Robots are plugins, so the same scenes rank different robots.

\subsection{Tasks and splits}\label{sec:tasks}
\textbf{Truck unloading} (task A) moves a floor-loaded load out of its carrier, an ISO 20\,ft, 40\,ft or 40\,ft high-cube
container, a 53\,ft semi-trailer or a 7.3\,m box truck, item by item, onto the robot's conveyor. \textbf{Depalletizing}
(task B) clears an EUR or GMA pallet stacked up to 1.8\,m onto a cell conveyor. Each task has four tiers,
from a uniform load (tier~0) to a load that shifted in transit (tier~3; Sec.~\ref{sec:gen}). Seeds form disjoint
splits: the \emph{full test split} holds 125 frozen scenes per task and tier (1{,}000), the first 20 of each
form the 160-scene \emph{mini split}, a \emph{dev split} of 160 frozen scenes serves development, and a
\emph{train split} of $10^6$ seeds generates training data.

\subsection{Robots and sensors}\label{sec:robots}
\textbf{Plugins.} A YAML plugin names the arm (URDF), the end effector (a cup array or a foam gripper with vacuum zones),
the base (fixed, mobile, or mobile with a lift), the sensors, the place region and a viewing pose that keeps the arm
out of its cameras' view. In Isaac Sim the robot is one articulation whose parts are all colliding rigid
bodies, from the arm links with their cable bundles to the gripper, chassis, mast, lift and conveyor; only parts that
share a joint or a housing do not collide, so no part can pass through another and avoiding contact is left to
planning. Planning, execution and the validity audit use the same hulls. As on a real controller,
a contact force above the plugin's limit stops the motion, and motions keep FANUC's joint ranges and speeds.

\textbf{Main track.} Each task has one robot, shared by every system. Trucks are unloaded by a mobile unloader with a
FANUC M-710iD/70 arm on a base that drives along the carrier, a lift, an on-board conveyor and a 0.40$\times$0.23\,m pad
of 40 bellows cups in 12 zones, with two tines below the pad that slide under a carton the cups alone cannot lift.
Pallets are cleared by a fixed cell with a FANUC R-2000iC/165F arm, a 0.60$\times$0.40\,m foam gripper with 32 vacuum
zones, an overhead camera and a conveyor. That a robot can empty every scene is not assumed: the oracle on it sets each
table's ceiling (Sec.~\ref{sec:baselines}). An \emph{extension track} runs more robots on the same scenes beside
their oracle ceilings: mobile unloaders with an M-20iD/35 and a collaborative CRX-30iA, and our partner's
commercial unloader as a private plugin.

\textbf{Sensors.} Each camera has one pinhole model shared by its depth image, point cloud and RGB image. Depth is
rasterized from the drawn geometry and passed through a structured-light model: noise
$\sigma=kz^2$~\cite{khoshelham2012kinect} with each data sheet's $k$, the shadow of the second lens, failures at depth
steps and grazing incidence, and dropouts on dark cartons, film, polybags and metal; a 360$^\circ$ lidar is ray-cast as
well. The M-710 observes with a mast camera, three low body cameras and a wrist camera, the R-2000 with an overhead
camera; we call the mast and the overhead camera the robots' base cameras. The robot occludes its own cameras and parks
its arm in the viewing pose before they observe. RGB comes from the RTX renderer (Sec.~\ref{sec:gen}) without changing
the trajectory.

\subsection{Protocol}\label{sec:protocol}
\textbf{Observations} are the sensor streams, proprioception and, at the start, the shipment's manifest: the item types
with their sizes and counts, as a warehouse system hands them to an unloading cell, but never where an item is. Item
poses, masses and the ledger are never exposed. Ranked runs are sandboxed, and a private key seeds the sensor
noise and start pose, so a system can neither replay the noise nor look a scene up. \textbf{Actions} come at two levels. A \emph{pick-level} action names a
face point and normal, optionally with a pad orientation and the cups to open, and the benchmark's pick executor
stages the base, approaches, seals, pulls out, carries and places the item. Its free-space motions keep 3\,cm from the
load as the robot's own last depth images show it, and it lets a load go only where the wrist force sensor reads it
standing. \emph{Low-level} actions (joint or tool-pose targets, base and lift targets and vacuum zones, one command or a
chunk per observation) serve end-to-end policies, and nothing plans or guards them. \textbf{Suction} follows one
robot-independent model built from data sheets: a cup seals only on a face it touches and lies fully within, and each
zone's vacuum follows from its generator's flow against the leaks through open cups and porous
board~\cite{schmalz_spb1}. Held cartons remain dynamic bodies pulled by force-limited seals, so what the cups cannot
carry lags and peels off, and a neighbor that touches an open zone comes along. The arms' data-sheet
ratings~\cite{fanuc_ds} apply to every lift. Details are in the supplement.

\section{Scene generation}\label{sec:gen}
\IfFileExists{sections/fig_simreal.tex}{
\begin{figure}[t]
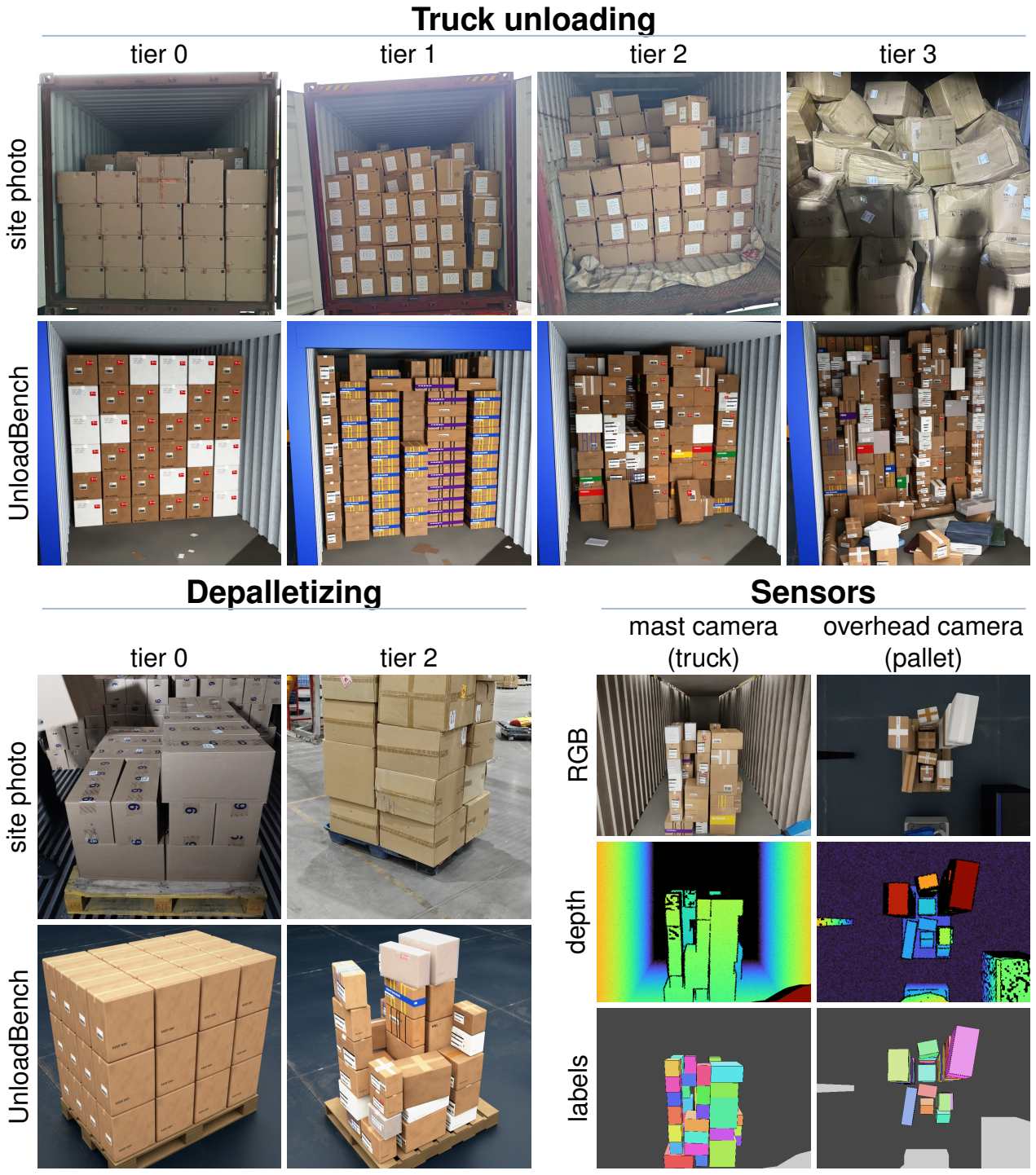
\centering\sffamily
\newcommand{\ublab}{\fontsize{6.5}{7.2}\selectfont}
\begin{tikzpicture}[x=1pt, y=1pt, inner sep=0, outer sep=0]
\pgfmathsetmacro{\ubW}{\linewidth}                
\pgfmathsetmacro{\ubL}{8}                          
\pgfmathsetmacro{\ubG}{1.5}                        
\pgfmathsetmacro{\ubS}{(\ubW-\ubL-3*\ubG)/4}       
\pgfmathsetmacro{\ubHd}{8.8}                       
\pgfmathsetmacro{\ubTl}{7.2}                       
\pgfmathsetmacro{\ubTm}{14.2}                      
\pgfmathsetmacro{\ubB}{\ubHd+\ubTl+2*\ubS+\ubG+2.5}
\pgfmathsetmacro{\ubSh}{(2*\ubS-\ubG)/3}           
\pgfmathsetmacro{\ubSw}{4*\ubSh/3}
\pgfmathsetmacro{\ubXs}{\ubW-2*\ubSw-\ubG}         
\node[anchor=base, font=\footnotesize\bfseries] at ({(\ubL+\ubW)/2}, {-\ubHd+2.6}) {Truck unloading};
\draw[ubMist] ({\ubL+1}, {-\ubHd+1.2}) -- ({\ubW-1}, {-\ubHd+1.2});
\foreach \k in {0,1,2,3} {
  \node[anchor=base, font=\ublab] at ({\ubL+\k*(\ubS+\ubG)+\ubS/2}, {-\ubHd-\ubTl+2.1}) {tier \k};
  \node[anchor=north west] at ({\ubL+\k*(\ubS+\ubG)}, {-\ubHd-\ubTl}) {\includegraphics[width=\ubS pt]{figs/simreal_col/truck\k_photo.jpg}};
  \node[anchor=north west] at ({\ubL+\k*(\ubS+\ubG)}, {-\ubHd-\ubTl-\ubS-\ubG}) {\includegraphics[width=\ubS pt]{figs/simreal_col/truck\k_scene.jpg}};}
\node[rotate=90, font=\ublab] at ({\ubL/2-0.4}, {-\ubHd-\ubTl-\ubS/2}) {site photo};
\node[rotate=90, font=\ublab] at ({\ubL/2-0.4}, {-\ubHd-\ubTl-1.5*\ubS-\ubG}) {\bench};
\node[anchor=base, font=\footnotesize\bfseries] at ({\ubL+\ubS+\ubG/2}, {-\ubB-\ubHd+2.6}) {Depalletizing};
\draw[ubMist] ({\ubL+1}, {-\ubB-\ubHd+1.2}) -- ({\ubL+2*\ubS+\ubG-1}, {-\ubB-\ubHd+1.2});
\foreach \k/\t in {0/0,1/2} {
  \node[anchor=base, font=\ublab] at ({\ubL+\k*(\ubS+\ubG)+\ubS/2}, {-\ubB-\ubHd-\ubTm+2.1}) {tier \t};
  \node[anchor=north west] at ({\ubL+\k*(\ubS+\ubG)}, {-\ubB-\ubHd-\ubTm}) {\includegraphics[width=\ubS pt]{figs/simreal_col/pallet\t_photo.jpg}};
  \node[anchor=north west] at ({\ubL+\k*(\ubS+\ubG)}, {-\ubB-\ubHd-\ubTm-\ubS-\ubG}) {\includegraphics[width=\ubS pt]{figs/simreal_col/pallet\t_scene.jpg}};}
\node[rotate=90, font=\ublab] at ({\ubL/2-0.4}, {-\ubB-\ubHd-\ubTm-\ubS/2}) {site photo};
\node[rotate=90, font=\ublab] at ({\ubL/2-0.4}, {-\ubB-\ubHd-\ubTm-1.5*\ubS-\ubG}) {\bench};
\node[anchor=base, font=\footnotesize\bfseries] at ({\ubXs+\ubSw+\ubG/2}, {-\ubB-\ubHd+2.6}) {Sensors};
\draw[ubMist] ({\ubXs+1}, {-\ubB-\ubHd+1.2}) -- ({\ubW-1}, {-\ubB-\ubHd+1.2});
\foreach \j/\c/\t/\u in {0/A/mast camera/(truck),1/B/overhead camera/(pallet)} {
  \node[anchor=base, font=\ublab] at ({\ubXs+\j*(\ubSw+\ubG)+\ubSw/2}, {-\ubB-\ubHd-\ubTm+9.3}) {\t};
  \node[anchor=base, font=\ublab] at ({\ubXs+\j*(\ubSw+\ubG)+\ubSw/2}, {-\ubB-\ubHd-\ubTm+2.1}) {\u};
  \foreach \i/\f in {0/rgb.jpg,1/depth.png,2/labels.png}
    \node[anchor=north west] at ({\ubXs+\j*(\ubSw+\ubG)}, {-\ubB-\ubHd-\ubTm-\i*(\ubSh+\ubG)}) {\includegraphics[width=\ubSw pt, height=\ubSh pt]{figs/sensor_\c_\f}};}
\foreach \i/\t in {0/RGB,1/depth,2/labels}
  \node[rotate=90, font=\ublab] at ({\ubXs-\ubL/2-0.4}, {-\ubB-\ubHd-\ubTm-\i*(\ubSh+\ubG)-\ubSh/2}) {\t};
\end{tikzpicture}%
\vspace{-2pt}
\caption{\textbf{Real loads and \bench scenes of matching difficulty} (trucks top, pallets bottom left) \textbf{and what the
robots see} (bottom right). Site photos, rated by a vision-language model and human experts
(Sec.~\ref{sec:gen}; trucks 1, 2, 2, 3; pallets 1, 2), above test scenes of matching tiers, path-traced, robot hidden. Bottom right: the
mast camera in a tier-2 truck and the overhead camera over a tier-2 pallet: real-time RGB, structured-light depth and
per-pixel face labels on one pixel grid.}\label{fig:simreal}
\vspace{-5pt}   
\end{figure}
}{}
The generator turns a task, a tier and a seed into a physics scene, deterministically. Site photos set the
arrangement and difficulty of the loads, the partner's delivery records set carton sizes and masses, and the
commercial unloader's planning snapshots set the scale of express parcels (Tab.~\ref{tab:real}). The supplement gives
every rule and parameter.

\textbf{Tiers.} On trucks, tier~0 is a full load of one standard carton in straight columns. Tier~1 stacks two or
three carton types in staggered columns whose front is ragged by 15--30\,cm. Tier~2 adds small express parcels
(35--45\,\% of the cartons), missing top cartons, leaning and turned cartons and floor debris. Tier~3 raises the share
of express parcels to 55--65\,\%, collapses one or two spans of the face onto the floor and adds polybag mailers and
mailing tubes. Every truck load spans the carrier, with 1--3\,m of further rows behind its face, and half of the
tier-1 to tier-3 faces (183 of the 1{,}000 test scenes) are rebuilt from held-out SCD photographs~\cite{lscd}. Pallets
range from one modular type in full layers (tier~0) to 5--7 store-order types with part of the stack
fallen, damaged and leaning cartons and, in tier~3, a collapsed corner.

\textbf{Calibration to site photos.} The tiers are tuned against 1{,}000 photographs of real loads taken at the partner's
customer sites. A vision-language model (Qwen3-VL-8B~\cite{bai2025qwen3vl}) and human experts rate how hard each load is for
a suction unloader, from 1 to 4: the model answers a fixed questionnaire on every photo and rendered scene, and the human experts reach
the same ratings. Real truck loads rate 1, 2 or 3 (309, 226 and
28 photos). Rendered from the door, the frozen dev scenes of tiers 0 to 3 rate 1, 1--2, 3 and 2--3: tiers 0 and 1
cover the common real loads, tiers 2 and 3 the hardest ones. Pallets behave alike. Fig.~\ref{fig:simreal} shows
matching pairs.

\textbf{Physics and freezing.} A carton is placed only where it stands with a 2.5$^\circ$ tilt margin. Every candidate
scene settles in Isaac Sim (PhysX TGS at 240\,Hz) and is held for 2\,s. It is drawn again as a whole, never repaired,
if an item moves or tilts beyond fixed bounds, or if some item cannot be taken off once nothing rests on it; 912 of the
1{,}000 test scenes passed at their first draw. The frozen scene files are the evaluation reference, and episodes are
deterministic on one CPU model with one physics thread.

\textbf{Rendering and training data.} RGB is rendered with the RTX renderer of Isaac Sim from the scenes' own geometry:
textured cartons whose rounded edges and bulges stay inside their collision boxes, corrugated carriers, five lighting
presets, and a camera model with blur, vignetting and noise. From the train split we release 300{,}800 labeled depth
frames (rendered with an earlier camera layout of the robots), 33k photoreal RGB-D frames and 3.5k verified pick
outcomes.

\section{Metrics}\label{sec:metrics}
\begin{table*}[t]\centering\footnotesize\setlength{\tabcolsep}{3pt}\renewcommand{\arraystretch}{0.86}
\caption{\textbf{Main results.} \ubs\,$\uparrow$ per tier (T0 to T3) and over all tiers (All, equal weights), \ecph and the
share of physically valid episodes (Valid, \%), per task. Top: the full test split; middle: the mini split, its first 20 scenes per task and tier, run by every system; bottom: the oracle on the extension track's robots (the redesign: Fig.~\ref{fig:redesign}). Input: D depth, GT ground truth.
$^\dagger$Privileged and unranked. Bold: the best ranked system per column.}\label{tab:main}
\fitcols{\textwidth}{14}{\begin{tabular}{ll*{14}{w{c}{\ubcolw}}}\toprule
 & & \multicolumn{7}{c}{Truck unloading (FANUC M-710iD/70)} & \multicolumn{7}{c}{Depalletizing (FANUC R-2000iC/165F)} \\
\cmidrule(lr){3-9}\cmidrule(lr){10-16}
System & Input & T0 & T1 & T2 & T3 & All & \ecph\,$\uparrow$ & Valid & T0 & T1 & T2 & T3 & All & \ecph\,$\uparrow$ & Valid \\\midrule
\multicolumn{16}{l}{\textit{Full test split (1{,}000 scenes)}} \\
Oracle (privileged)$^\dagger$ & GT & 95.5 & 75.2 & 54.3 & 48.5 & 68.4 & 83 & 100 & 98.8 & 99.6 & 81.8 & 75.7 & 89.0 & 199 & 100 \\
\quad perceived obstacles$^\dagger$ & GT+D & 90.2 & 56.3 & 38.2 & 33.9 & 54.7 & 73 & 100 & 85.5 & 95.9 & 88.8 & 82.3 & 88.1 & 156 & 100 \\
Reference stack & D & 12.7 & 0.5 & 0.1 & 0.3 & 3.4 & 20 & 100 & 75.4 & 58.6 & 36.0 & 28.4 & 49.6 & 105 & 100 \\
\rowcolor{ubOursBg} Dual world model (ours) & RGB-D & \textbf{96.0} & \textbf{33.1} & \textbf{15.4} & \textbf{10.6} & \textbf{38.8} & 53 & 97 & \textbf{87.9} & \textbf{91.0} & \textbf{61.7} & \textbf{56.4} & \textbf{74.3} & 140 & 100 \\
\midrule
\multicolumn{16}{l}{\textit{Mini split (160 scenes)}} \\
Oracle (privileged)$^\dagger$ & GT & 97.6 & 71.7 & 53.2 & 46.8 & 67.3 & 81 & 100 & 100.0 & 100.0 & 85.5 & 70.2 & 88.9 & 200 & 100 \\
\quad perceived obstacles$^\dagger$ & GT+D & 90.9 & 58.9 & 41.5 & 33.9 & 56.3 & 73 & 100 & 84.0 & 97.4 & 91.3 & 83.1 & 88.9 & 151 & 100 \\
Reference stack & D & 11.7 & 0.0 & 0.4 & 0.8 & 3.2 & 19 & 100 & 74.5 & 58.8 & 33.8 & 32.0 & 49.8 & 103 & 100 \\
\quad top-down rule & D & 26.8 & 0.2 & 0.4 & 0.4 & 7.0 & 21 & 100 & 78.5 & 59.9 & 33.1 & 31.4 & 50.7 & 104 & 100 \\
\quad random rule & D & 0.8 & 0.0 & 0.0 & 0.3 & 0.3 & 12 & 100 & 75.9 & 58.5 & 31.0 & 31.5 & 49.2 & 100 & 100 \\
VLM picker & RGB-D & 0.6 & 0.1 & 0.0 & 0.4 & 0.3 & 6 & 100 & 77.8 & 57.1 & 32.3 & 32.7 & 50.0 & 102 & 100 \\
\quad 32B model & RGB-D & 0.0 & 0.0 & 0.0 & 0.4 & 0.1 & 7 & 100 & 79.5 & 60.8 & 34.2 & 32.0 & 51.6 & 105 & 100 \\
$\pi_{0.5}$ (fine-tuned) & D & 0.0 & 0.0 & 0.0 & 0.0 & 0.0 & 0 & 99 & 0.0 & 0.0 & 0.0 & 0.0 & 0.0 & 0 & 100 \\
ACT & D & 0.0 & 0.0 & 0.0 & 0.0 & 0.0 & 0 & 91 & 0.0 & 0.0 & 0.0 & 0.0 & 0.0 & 0 & 100 \\
\rowcolor{ubOursBg} Dual world model (ours) & RGB-D & \textbf{92.9} & \textbf{24.5} & \textbf{21.6} & \textbf{11.4} & \textbf{37.6} & 53 & 98 & \textbf{95.4} & \textbf{94.4} & \textbf{69.3} & \textbf{60.6} & \textbf{79.9} & 150 & 100 \\
 
\midrule
\multicolumn{16}{l}{\textit{Extension track (mini split)}} \\
FANUC M-20iD/35$^\dagger$ & GT & 9.2 & 25.9 & 25.6 & 31.2 & 23.0 & 52 & 100 & 85.4 & 68.5 & 86.7 & 73.3 & 78.4 & 165 & 100 \\
FANUC CRX-30iA$^\dagger$ & GT & 0.9 & 16.2 & 9.4 & 20.6 & 11.8 & 25 & 100 & 68.8 & 55.0 & 63.8 & 60.6 & 62.1 & 90 & 100 \\
Commercial unloader$^\dagger$ & GT & 93.8 & 23.8 & 22.2 & 19.3 & 39.8 & 76 & 100 & 12.3 & 21.4 & 24.6 & 12.8 & 17.8 & 56 & 100 \\
\quad redesigned$^\dagger$ & GT & 93.9 & 43.4 & 42.8 & 50.2 & 57.6 & 99 & 100 & 84.4 & 87.0 & 91.4 & 79.2 & 85.5 & 214 & 100 \\
 
\bottomrule
\end{tabular}}
\vspace{-4pt}
\end{table*}

Everything below is computed on the benchmark side from ground truth; what a system reports about its own picks
enters only as a claim to be checked.
\textbf{Ledger.} An item is \emph{delivered} if the robot carried it for at least 0.3\,s, let it go, and it rests on
the conveyor (vertical speed below 2\,cm/s for 0.25\,s); an item that falls off the conveyor loses its delivery. An
item is \emph{disturbed} if it was not delivered and moved more than 5\,cm from its start pose, so a neighbor dragged
along counts. It is \emph{collapsed} if it dropped more than 15\,cm or
tilted more than 30$^\circ$ from its start pose, or from its release pose if it fell from the gripper. A
\emph{false success} is a pick the system claims that the ledger does not credit.

\textbf{Physical validity.} Every logged frame is audited, with the motion between frames interpolated: the robot's
link hulls, gripper boxes and chassis and every carried item are checked against the carrier, the floor, the pallet, the load and the robot's own body. An episode is \emph{void}, and scores zero, if (i)~a robot part or a carried item penetrates the carrier, the floor,
the pallet, the conveyor or the robot itself by more than 5\,mm or (ii)~the robot's center of mass leaves its support
polygon: no real robot could do either. A carton that the robot or its load presses into by more than 5\,mm, or with
more than 2.5\,kN averaged over 50\,ms (\emph{crushed}; the compression strength of corrugated
boxes~\cite{mckee1963compression}), counts as damaged, like a collapsed one: a real carton would dent or crush, and the
job would go on. No contact is exempt.

\textbf{Workload and budgets.} An episode with $N$ items has the \emph{workload} $W=\min(N,40)$ and an
\emph{attempt budget} of $A=\lceil 1.5W\rceil$ attempts, an attempt being one switching-on of the vacuum. It ends when
$W$ items are delivered, when the $A$ attempts are spent, when a time budget of 180\,s of simulated time per budgeted
attempt runs out, after $4A$ pick-level actions, or when the system declares that it is done. A full-job board
(supplement) uses $W=N$ on 80 test scenes and ranks its three systems as the main board does.

\textbf{Scores.} With $D_W=\min(D,W)$ of $D$ delivered items, $S$ disturbed and $C$ damaged items (collapsed, pressed in or crushed, each once), robot time
$T$ and validity $v\in\{0,1\}$, the UnloadBench Score and effective cases per hour are
\begin{align}
\ubs &= 100\, v \max\!\Big(0,\ \frac{D_W - 0.5\,S - 2\,C}{W}\Big),\label{eq:ubs}\\
\ecph &= v\, \frac{3600\, D_W}{T + 30\,\text{s}\cdot C + 8\,\text{s}\cdot (W-D_W)}.\label{eq:ecph}
\end{align}
\ubs is the leaderboard score. \ecph is the throughput of the whole job: each damaged item costs 30\,s of clean-up
and each item of the workload left behind costs 8\,s, the active pace of human workers (Sec.~\ref{sec:real}). It
rises with every further delivery, so neither stopping early nor doing nothing pays. Scores are averaged over the scenes of a tier, then over the four tiers with equal weights; each task has its own
leaderboard, and a missing or failed episode scores zero. We report paired 95\,\% bootstrap intervals and paired
differences with Holm-adjusted $p$-values. Rankings hold under varied weights (Kendall's $\tau_b\ge\sSensTauMin$) and on
subsamples of 20 scenes per task and tier; the supplement adds rank intervals and \ubs without the floor at zero.

\section{Grounding in real deployments}\label{sec:real}
Besides the site photos and delivery records behind the generator, \bench draws on three sources from a production
deployment of the commercial unloader (Tab.~\ref{tab:real}); the closed loop itself stays in simulation in this
version.

\textbf{Planning snapshots.} 379 planning snapshots of mid-job walls in a box body show near-square express cartons
(median 0.24$\times$0.24\,m), the scale of the generator's express parcels.

\IfFileExists{sections/fig_incident_main.tex}{
\begin{figure}[t]\centering
\begin{tikzpicture}[x=\linewidth, y=\linewidth, inner sep=0, outer sep=0]
\foreach \k/\t in {0/0.00,1/4.75,2/5.50,3/6.00} {
  \pgfmathsetmacro{\ubx}{mod(\k,2)*0.50316}\pgfmathsetmacro{\uby}{-floor(\k/2)*0.28579}
  \node[anchor=north west] (p) at (\ubx,\uby) {\includegraphics[width=0.49684\linewidth]{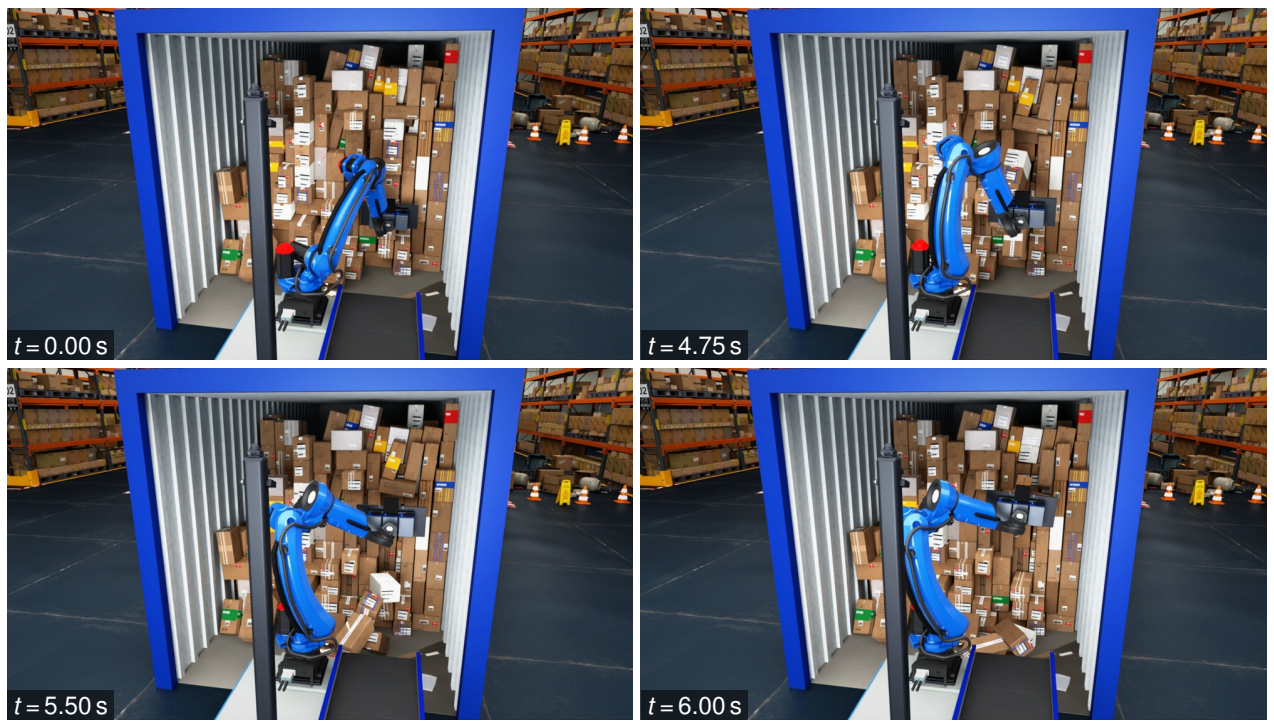}};
  \node[anchor=south west, inner sep=1.1pt, fill=black, fill opacity=0.55, text opacity=1, text=white, font=\sffamily\tiny] at (p.south west) {\textit{t}\,=\,\t\,s};}
\end{tikzpicture}%
\vspace{-2pt}
\caption{\textbf{A real failure mode in the simulator.} As the target is pulled out, the seven cartons resting on it sag
into the gap and fall 0.9 to 1.9\,m ($t$ after the pull-out starts). The ledger counts them without asking the system; a
rerun is identical.}\label{fig:incident}
\vspace{-5pt}   
\end{figure}
}{}
\textbf{Reviewed picks.} A person reviewed 1{,}125 picks of the commercial unloader on seven days on the camera frames
before and after each pick. Of the 1{,}018 picks whose outcome is observable, 21 had an incident: 2.1\,\% (95\,\% CI
[1.3, 3.0], clustered by video; 2.0 to 3.7\,\% if the 17 further picks that could not be decided count as clean or as incidents), though the
two review batches differ (1.7\,\% of 926 vs.\ 5.4\,\% of 92 picks). Most often a neighboring carton is dragged off the
wall as the target is pulled out (15 of 21); cartons above the target fall into the gap (3), neighbors tilt (2) and one
target is dropped. The simulator reproduces these mechanisms (Fig.~\ref{fig:incident} shows one frame by frame).

\textbf{Human workers.} Fixed-camera videos of manual truck unloading (240 videos, 100\,h) yield 9{,}387 picks. Workers follow
no single rule (40\,\% take the highest visible carton, 30\,\% would by chance), and at a median of 8\,s between picks
they keep an active pace of 446 cases per hour (95\,\% CI 407 to 498), below the roughly 800 per hour of a
worker in top form~\cite{pace_spectrum}. It sets the manual completion time in \ecph.

\textbf{Release.} Subject to the partner's agreement, we release, as UnloadBench-Real, the statistics and the screened frames around each
reviewed and human pick; frames showing a person, a readable word or a logo are withheld.

\begin{table}[t]\centering\footnotesize\renewcommand{\arraystretch}{0.86}
\caption{Real data in \bench and how it is used.}\label{tab:real}
\fittotab{\columnwidth}{6}{\begin{tabular}{lll}\toprule
source & size & use \\\midrule
site photos & 1{,}000 photos & load arrangement, tiers \\
delivery records & 51 carton types, 17 days & carton sizes and masses \\
planning snapshots & 379 walls, one day & express parcel scale \\
reviewed picks & 1{,}125 picks & failure rates and modes \\
worker videos & 100\,h, 9{,}387 picks & pick orders, manual pace \\\bottomrule
\end{tabular}}
\vspace{-3pt}
\end{table}

\section{Baselines}\label{sec:baselines}
All systems but the end-to-end policies act through pick-level actions and the same pick executor, so they differ
in perception and decision only.
\textbf{Oracle} (privileged, unranked). The oracle reads ground truth: the items that can be taken now, the face most facing the
robot (walls) or facing up (pallets), a grip planned with the true mass and center of mass, multi-picks of adjacent
coplanar faces, the M-710's tines where its cups cannot lift a carton, and the executor's clearance from the true item
boxes. While it drags an item out it
watches the load: a neighbor that moves more than 5\,cm stops the drag and the item is put back. It is a strong
reference, not a proven upper bound, and sets each robot's ceiling.

\textbf{Reference stack.} A perception-only pipeline on depth alone. Faces are segmented at depth discontinuities
and at the seams of touching cartons, fitted to the manifest's carton sizes, and kept if the gripper can hold them and
reach them as the camera sees the way. A front-top rule picks among them: the highest face within
5\,cm of the nearest.

\textbf{VLM picker.} The reference stack's candidate faces are numbered on the RGB image (set-of-mark
prompting~\cite{yang2023som}), and Qwen3-VL-8B~\cite{bai2025qwen3vl} (or 32B), prompted to choose the face that is safest to
remove now, picks one; the front-top rule decides when it gives no valid answer.

\textbf{Dual world model} (ours). It pairs a perception network on frozen DINOv3~\cite{simeoni2025dinov3}, which maps
the base camera's RGB-D image to per-pixel maps of the load, with action-conditioned heads that predict whether an
item comes off and which others its removal moves. It ranks the candidates that the oracle's own
rules give on boxes built from the sensors (fitted to the manifest's carton sizes and kept across frames) by the chance of
a clean pick that comes off, stays held and leaves the others still. All parts are trained on the train split, the
heads on verified pick outcomes.

\textbf{End-to-end policies} drive the robot through low-level chunks from the base camera's depth image and
proprioception. They are trained with LeRobot~\cite{cadene2024lerobot} on the oracle's
demonstrations (35 truck and 40 pallet training episodes at 10\,Hz): $\pi_{0.5}$~\cite{intelligence2025pi05}
fine-tuned with LoRA (rank 32) and ACT~\cite{zhao2023act} trained from scratch, both predicting
50-step chunks. A policy runs its whole chunk per observation and gives up after 600\,s of
simulated time without a sealed cup.

\section{Experiments}\label{sec:exp}
\textbf{Setup.} On the main-track robots and one benchmark version, the oracle, the reference stack and our dual world
model run the full test split, the others the mini split.

\IfFileExists{sections/fig_rollouts.tex}{
\begin{figure}[t]\centering
\IfFileExists{sections/fig_rollouts_col_body.tex}{\input{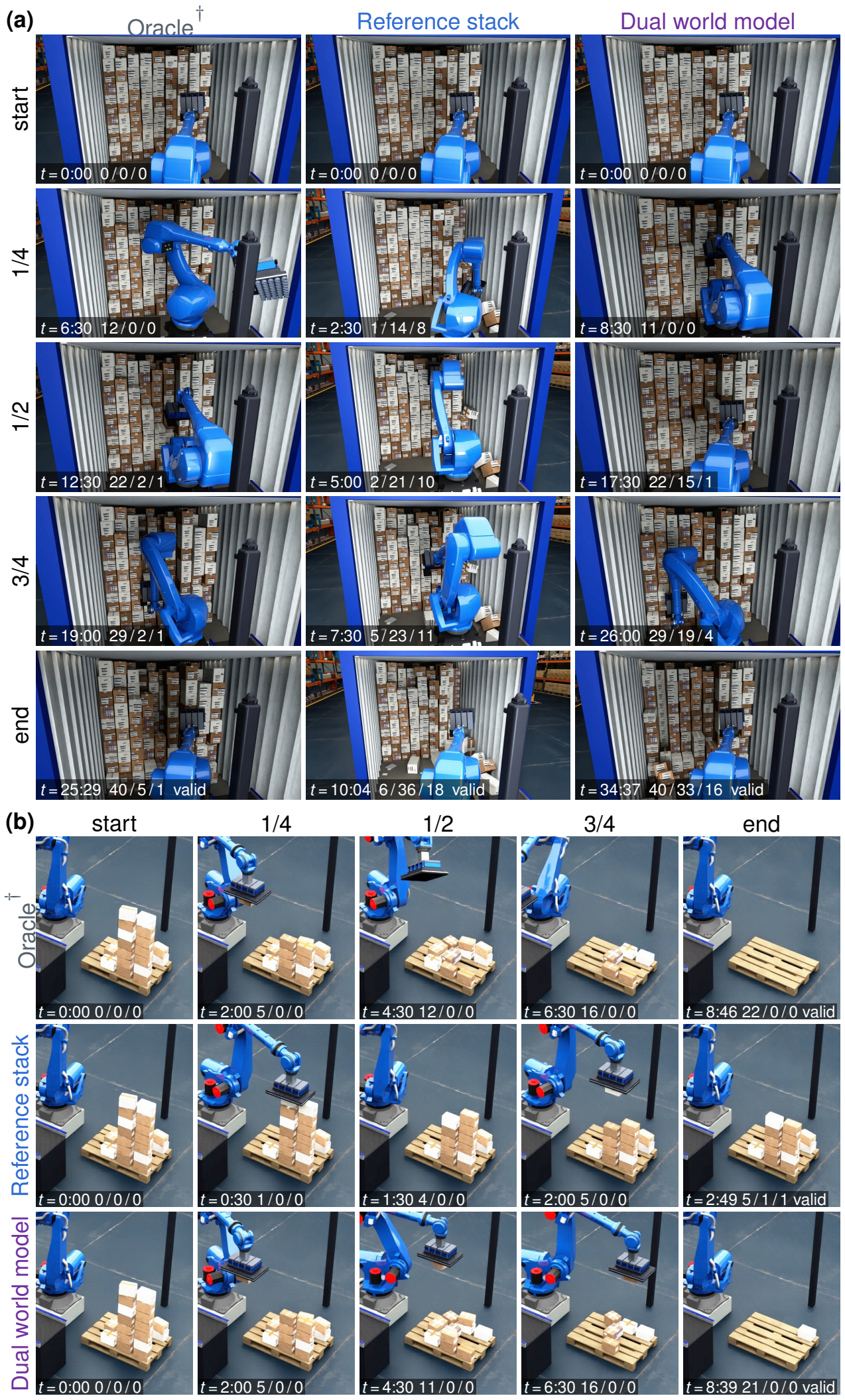}}{\fbox{\parbox[c][3.2cm][c]{0.96\linewidth}{\centering\color{red}rollout stills: rendering}}}%
\vspace{-2pt}
\caption{\textbf{Three systems on (a) the same test truck} (tier~1, M-710, door view) \textbf{and (b) the same test pallet}
(tier~2, R-2000), from start to end. Corners: time $t$, delivered\,/\,disturbed\,/\,collapsed items and, at the end,
the verdict. $^\dagger$Privileged.}\label{fig:rollouts}
\vspace{-5pt}   
\end{figure}
}{}
\textbf{Main results.}\label{sec:main} Tab.~\ref{tab:main} gives the scores. \emph{The oracle} clears pallets almost completely at tiers 0 and 1 (\ubs
\uOrPZero{} and \uOrPOne) and keeps \uOrPHard{} at tiers 2 and 3; on trucks it falls from \uOrTZero{} at tier 0 to
\uOrTThree{} at tier 3 though it delivers \dlvOrTHard\,\% of the workload at tiers 2--3: there a pull sets neighbors falling
(\dmgOrTHard{} damaged cartons per episode), unforeseen by perfect perception. \emph{The reference stack} stays close to the oracle only on simple pallets (\uRefPZero{} at tier 0) and
scores almost nothing on trucks (\uRefTAll{} over all tiers), where it declares occluded walls done early (Fig.~\ref{fig:rollouts}). \emph{Our dual world model} is the best of the
ranked systems on both tasks (first in \pFirstOursT\,\% and \pFirstOursP\,\% of bootstrap replicates): paired on the same scenes it gains $+\gOursRefT$ \ubs [$+\gOursRefTlo$, $+\gOursRefThi$]
over the reference stack on trucks and $+\gOursRefP$ [$+\gOursRefPlo$, $+\gOursRefPhi$] on pallets (Holm-adjusted
$p{\le}\pOursRefT$), a gain of the whole system, whose perception and decision both differ. It comes close to the oracle where the load is visible (\uOursPAll{} against \uOrPAll{} on pallets
seen from above, \uOursTZero{} on tier-0 trucks) but reaches only \uOursTHard{} on tier-2 and tier-3 trucks,
\pctOursOrTHard\,\% of the oracle there. \emph{The VLM picker} chooses faces about as well as the reference stack on
pallets but not on trucks, also with a four times larger model (\uVlmBigPAll{} and \uVlmBigTAll), and \emph{the end-to-end policies} deliver almost nothing on either task.

\textbf{Where perception fails.}\label{sec:analysis}\looseness=-1{} The gap to the oracle opens where the load is occluded, and much of it before any
pick is chosen: given the oracle's picks but only the obstacles its own depth images show (perceived obstacles in
Tab.~\ref{tab:main}), the executor keeps \pctOroffOrT\,\% of the oracle's truck score, \uOroffTTwo{} against \uOrTTwo{} at
tier 2, since unseen space must be avoided. The oracle is a reference and no upper bound (Sec.~\ref{sec:baselines}):
with perceived obstacles the executor scores above it on tier-2 and tier-3 pallets. \declOursT{} of our \nOursTOneThree{} tier-1 to
tier-3 truck episodes then ended because it found nothing it would pick: boxes it
remembered from earlier frames, or inferred from a load seen on a carton's top, seemed to rest on most of the cartons
its cameras still saw. \nVoidPickLevel{} of the pick-level systems' \nPickLevel{} episodes are void, while the
end-to-end policies press a carton in or crush it in \pressEtoELo{} to \pressEtoEHi\,\% of their episodes. The ledger
finds \fsOursT{} false successes in our \nOursT{} truck episodes, \fsOrT{} for the oracle and \fsRefT{} for the
reference stack.

\IfFileExists{sections/fig_pickjob.tex}{
\begin{figure}[t]\centering
\includegraphics[width=\linewidth]{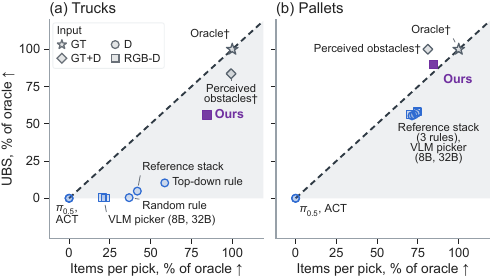}%
\caption{\textbf{Single picks against whole jobs} on the mini split, (a)~trucks and (b)~pallets: items delivered per pick
attempt and \ubs in \% of the oracle's on the same scenes. Below $y{=}x$ (shaded) a system scores less over the job
than its picks suggest. Top-down, random: the reference stack's other rules.
$^\dagger$Privileged.}\label{fig:pickjob}
\end{figure}
}{}
\textbf{Simulation vs.\ real; single picks vs.\ whole jobs.}\label{sec:simreal}\looseness=-1{} The simulated incident modes are those
of the reviewed picks (Sec.~\ref{sec:real}), and their rate is higher (tier-0 trucks: \incOrTZero\,\% of the oracle's
picks, \incOursTZero\,\% of ours, 2.1\,\% [1.3, 3.0] for the commercial unloader, whose reviewers see less than the ledger's 5\,cm). Single picks misjudge whole jobs (Fig.~\ref{fig:pickjob}): on trucks our dual world model delivers \pctYieldOursOrT\,\% of the
oracle's items per pick but reaches \pctOursOrT\,\% of its \ubs, the reference stack \pctYieldRefOrT\,\% and
\pctRefOrT\,\%; items per pick explain only part of an episode's score (Kendall $\tau$ \tauLo{} to \tauHi).

\IfFileExists{sections/num_ext.tex}{
\newcommand{\extRefMaxT}{0.1}
\newcommand{\extRefAttALo}{16}
\newcommand{\extRefAttAHi}{37}
\newcommand{\extRefDlvAHi}{5.3}
\newcommand{\extRefAttBLo}{0.1}
\newcommand{\extRefAttBHi}{1.7}
\newcommand{\extCommT}{39.8}
\newcommand{\extCommP}{17.8}
\newcommand{\extCommRT}{57.6}
\newcommand{\extCommRP}{85.5}
\newcommand{\extCommKT}{44.8}
\newcommand{\extCommKP}{22.6}
}{}
\IfFileExists{sections/fig_redesign.tex}{
\begin{figure}[t]\centering
\vspace*{2pt}%
\begin{tikzpicture}[x=\linewidth, y=\linewidth, inner sep=0, outer sep=0]
\foreach \k/\t/\x in {a/as built/0, b/redesigned/0.5025} {
  \node[anchor=north west] (p\k) at (\x,0) {\includegraphics[width=0.4975\linewidth]{figs/redesign_\k.jpg}};
  \node[anchor=south west, inner sep=1.1pt, fill=black, fill opacity=0.55, text opacity=1, text=white, font=\sffamily\tiny] at (p\k.south west) {(\k) \t};}
\end{tikzpicture}\par\vspace{3pt}%
{\sffamily\fontsize{6.5pt}{7.6pt}\selectfont\setlength{\tabcolsep}{0pt}\renewcommand{\arraystretch}{1.12}%
\begin{tabular*}{\linewidth}{@{\extracolsep{\fill}}lrrrrrr@{}}
 & Walls (m) & Nose (m) & Belt (m) & Lift (m) & Trucks (UBS) & Pallets (UBS) \\\hline
(a) & 0.90 & 0.47 & 0.93 & 0.30 & \extCommT & \extCommP \\
(b) & 0.62 & 0.23 & 0.65 & 0.60 & \extCommRT & \extCommRP \\
\end{tabular*}\par}%
\caption{\textbf{A redesign scored before it is built:} the commercial unloader (a)~as built and (b)~redesigned around the same arm.}\label{fig:redesign}
\end{figure}
}{}
\textbf{Extension track.}\label{sec:private} On the mini split the oracle's truck ceiling falls with the robot
(Tab.~\ref{tab:main}, bottom; the grippers' vacuum data are assumed), and on these robots the reference stack scores at most \extRefMaxT{} per
truck tier (supplement, Tab.~S21). A ceiling also scores a redesign (Fig.~\ref{fig:redesign}; supplement): with a lower,
shorter body and a longer lift the commercial unloader rises from \extCommT{} to \extCommRT{} on trucks and
\extCommP{} to \extCommRP{} on pallets.

\section{Limitations and conclusion}\label{sec:concl}
\textbf{Limitations.} Items other than polybags are rigid, suction leakage is estimated, the
real data come from one partner's deployment, and there is no closed-loop real-robot track.

\textbf{Conclusion.} \bench scores complete unloading systems in closed loop, on outcomes it verifies and on
actions a real robot could perform. Single picks compress the gaps that the whole job reveals; perception-based systems
fall far below what their robots allow where the load is occluded (\pctOursOrT\,\% of the oracle on trucks,
\pctOursOrP\,\% on pallets seen from above); and few pick-level episodes are void, but end-to-end policies press cartons in or crush them
in \pressEtoELo{} to \pressEtoEHi\,\% of theirs. Code, public plugins, frozen scenes, baselines and all
episode records are released (supplement).

\section*{Acknowledgements}
We thank SENAD for supporting this work, including access to its commercial unloader and robot models, photos, delivery records and videos from its deployments, and computing resources.


{
    \small
    \bibliographystyle{ieeenat_fullname}
    \bibliography{refs}
}

\clearpage
\newcount\ubsupp\ubsupp=0
\loop\ifnum\ubsupp<27\relax\advance\ubsupp by 1
\thispagestyle{empty}\null\begin{tikzpicture}[remember picture,overlay]\node[inner sep=0pt] at (current page.center){\includegraphics[page=\the\ubsupp]{supp.pdf}};\end{tikzpicture}\clearpage\repeat
\end{document}